\documentclass[11pt]{article}

\usepackage[preprint]{acl}

\usepackage{times}
\usepackage{latexsym}
\usepackage{inconsolata}
\usepackage[utf8]{inputenc} % allow utf-8 input
\usepackage[T1]{fontenc}    % use 8-bit T1 fonts
\usepackage{hyperref}       % hyperlinks
\usepackage{url}            % simple URL typesetting
\usepackage{booktabs}       % professional-quality tables
\usepackage{amsfonts}       % blackboard math symbols
\usepackage{nicefrac}       % compact symbols for 1/2, etc.
\usepackage{microtype}      % microtypography
\usepackage{xcolor}         % colors
\usepackage{graphicx}
\usepackage{caption}
\usepackage{subcaption}
\usepackage{xspace}
\usepackage{amsmath}
\usepackage{amssymb}
\usepackage{tabularx}
\usepackage{algorithm}
\usepackage{algpseudocode}
\usepackage{multirow}
\usepackage{makecell}
\usepackage{color,colortbl}
\usepackage{wrapfig}
\usepackage{fontawesome5}
\usepackage{amsthm}

\newcommand{\mymethod}{\textsc{Reprise}\xspace}

\newcommand{\showdiff}[2]{%
    \makecell{#1\\{\small\textcolor{red}{(+#2)}}}%
}
\newtheorem{proposition}{Proposition}

\title{Recovering Tool Caches from Mutable Contexts via Projection Steering}

\author{
    \textbf{Nuowei Liu\textsuperscript{1,2}\thanks{\ Work done during an internship at Microsoft.},
    Lu Wang\textsuperscript{2}\thanks{\ Corresponding authors},
    Hang Dong\textsuperscript{2},
    Bo Qiao\textsuperscript{2},
    Chaoyun Zhang\textsuperscript{2},} \\
    \textbf{Fangkai Yang\textsuperscript{2},
    Pu Zhao\textsuperscript{2},
    Si Qin\textsuperscript{2},
    Mingzheng Li\textsuperscript{2},
    Zhengxin Zeng\textsuperscript{2},} \\
    \textbf{Ruiheng Chang\textsuperscript{2},
    Weihao Han\textsuperscript{2},
    Yuefeng Zhan\textsuperscript{2},
    Hao Sun\textsuperscript{2},
    Weiwei Deng\textsuperscript{2},} \\
    \textbf{Yuanbin Wu\textsuperscript{1}\footnotemark[2],
    Qingwei Lin\textsuperscript{2},
    Saravan Rajmohan\textsuperscript{2},
    Qi Zhang\textsuperscript{2}} \\
    \textsuperscript{1}School of Computer Science and Technology, East China Normal University \\
    \textsuperscript{2}Microsoft \\
    \texttt{nwliu@stu.ecnu.edu.cn},
    \texttt{wlu@microsoft.com},
    \texttt{ybwu@cs.ecnu.edu.cn}
}

\begin{document}
\maketitle
\begin{abstract}
Long-horizon agents solve complex tasks through multi-turn tool calling, where tool responses dominate the trajectory tokens and incur substantial prefill costs. Under periodic context compaction, identical tool responses frequently reappear after a different prefix and at different positions, yet they still have to be re-prefilled. Existing Key-Value (KV) cache reuse techniques either require identical prefixes or rely on caches precomputed offline, and thus cannot effectively reuse tool responses produced on the fly. The key challenge is that a cached tool response already encodes the influence of its original prefix, which must be removed and replaced by that of the new prefix at a lower cost than full recomputation, especially for hybrid models whose recurrent states compress the prefix and the response jointly. To this end, we propose \mymethod, which steers the cached hidden states of tool responses along the mean representation directions of the original and new prefixes, rebuilding both the KV caches and the recurrent states with only a few recomputed tokens. On SWE-Bench Pro and BrowseComp-Plus, \mymethod stays within 1.66\% of full recomputation in mean accuracy across Pi and Codex. Meanwhile, it outperforms the state-of-the-art baseline by up to 8.00\% and reduces its agent timeout rate by up to 47.17\%, while recontextualizing long tool responses \(1.46\times\) faster.
\end{abstract}

\section{Introduction}
\label{sec:intro}
Long-horizon agents tackle tasks across domains such as coding and research through multi-turn interactions with tool calling \citep{yang2024swe,zheng2025deepresearcher}. As these interactions accumulate, tool responses account for roughly 60\%--80\% of trajectory tokens \citep{lindenbauer2025complexity,xiao2026reducing}, resulting in substantial prefill costs. Meanwhile, growing trajectories need periodic context compaction to stay within the context window.

\begin{figure*}[!htb]
    \centering
    \begin{subfigure}[b]{0.68\textwidth}
        \centering
        \includegraphics[width=\linewidth]{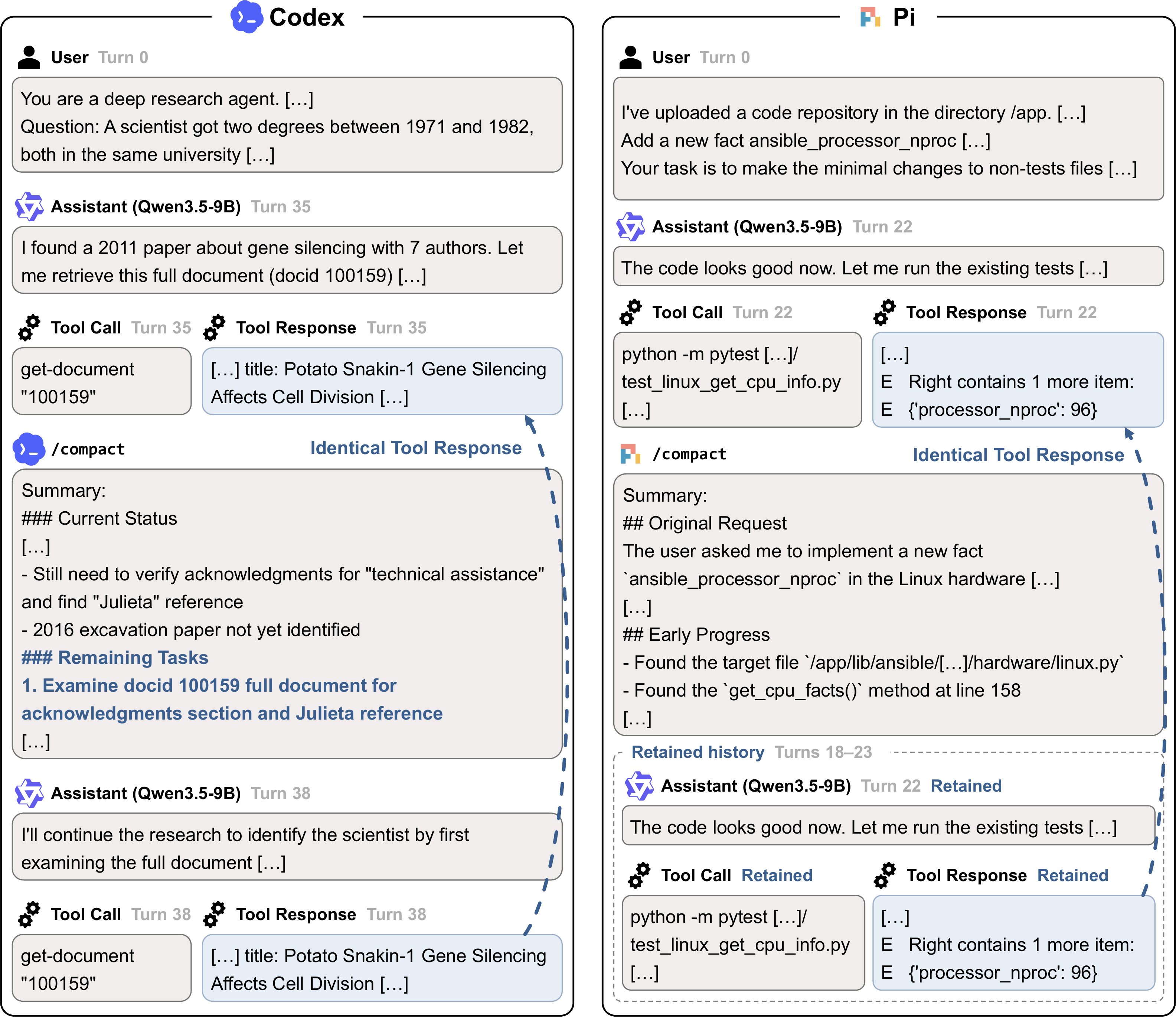}
        \caption{}
        \label{fig:intro-cases}
    \end{subfigure}
    % \hspace{0.02\textwidth}
    \begin{subfigure}[b]{0.28\textwidth}
        \centering
        \begin{subfigure}[b]{\linewidth}
            \centering
            \includegraphics[width=0.8\linewidth]{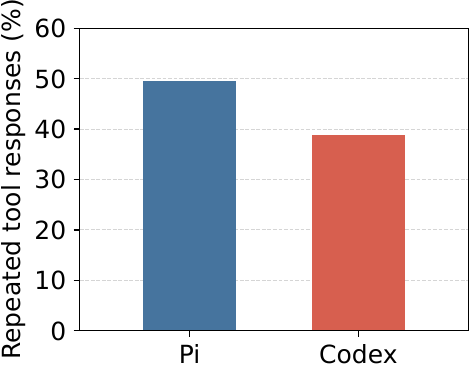}
            \caption{}
            \label{fig:intro-reuse}
        \end{subfigure}
        
        \vspace{-3pt}
        
        \begin{subfigure}[b]{\linewidth}
            \centering
            \includegraphics[width=0.8\linewidth]{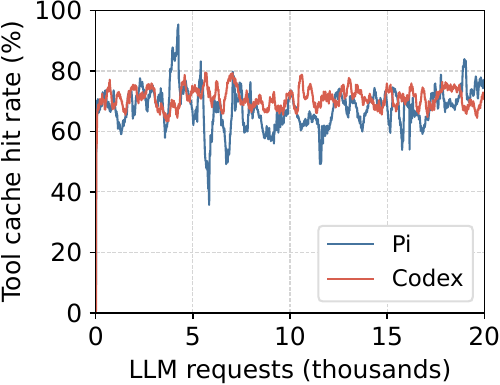}
            \caption{}
            \label{fig:intro-hit-rate}
        \end{subfigure}

        \vspace{-3pt}

        \begin{subfigure}[b]{\linewidth}
            \centering
            \includegraphics[width=0.8\linewidth]{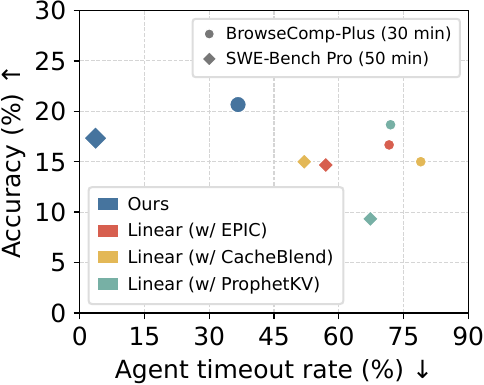}
            \caption{}
            \label{fig:intro-timeout-mean}
        \end{subfigure}
    \end{subfigure}
    \caption{Repeated tool calls in long-horizon agents powered by Qwen3.5-9B \citep{qwen2026qwen35}. \textbf{(a)} Two compaction scenarios: Codex repeats an evicted tool call, and Pi appends its retained history verbatim after the summary. In both cases, the same tool response (highlighted in blue) follows a new prefix. \textbf{(b)} Repeated responses account for 49.5\% (Pi) and 38.9\% (Codex) of tool calls on BrowseComp-Plus. \textbf{(c)} Token-weighted tool-cache hit rates over the first 20K requests, averaging 67.8\% (Pi) and 71.0\% (Codex). \textbf{(d)} Accuracy versus timeout rate. Our method achieves higher accuracy with significantly fewer timeouts than the baselines.}
    \label{fig:intro}
\end{figure*}

In this paper, we focus on the contexts of tool responses, which become mutable under compaction.\footnote{Here, mutable refers to the context: unlike the immutable documents in EPIC \citep{hu2024epic}, a tool response is cached under a prefix that compaction later replaces.} Compaction may evict tool responses that the ongoing task still needs, causing agents to repeat tool calls to recover them \citep{min2026toward}. Furthermore, some agents keep their recent histories, including tool responses, and append them verbatim after the compaction summary \citep{packer2023memgpt,ye2025agentfold}. As illustrated in Figure~\ref{fig:intro-cases}, both scenarios cause identical tool responses to reappear in the context after a different prefix and at different positions. This repetition is common in practice. As shown in Figure~\ref{fig:intro-reuse}, repeated responses account for 49.5\% and 38.9\% of the tool calls made by Pi \citep{earendil2026pi} and Codex \citep{openai2025codex} on BrowseComp-Plus \citep{chen2026browsecomp}, respectively. Both agents also sustain high tool-cache hit rates in Figure~\ref{fig:intro-hit-rate}, suggesting substantial opportunities for reusing the tool caches.

Formally, let \(s(P)\) denote the model state after processing a prefix \(P\), including the KV caches and, for hybrid models \citep{qwen2026qwen35}, the recurrent states. Compaction moves a tool response \(T\) from its original prefix \(P_o\) to a new prefix \(P_n\) (i.e., from \(P_o \Vert T\) to \(P_n \Vert T\)). Our goal is to approximate \(s(P_n \Vert T)\) by reusing the cache of \(T\) captured under \(P_o\), at a lower cost than re-prefilling \(T\).

However, existing KV cache reuse techniques fall short in this setting. Prefix caching \citep{zheng2024sglang,kwon2023efficient} reuses caches only across identical prefixes and thus cannot reuse the cache of \(T\) once \(P_o\) is replaced by \(P_n\). Position-Independent Caching (PIC) \citep{hu2024epic,yao2025cacheblend} enables reuse across prefixes and positions, but relies on document chunks precomputed offline for Retrieval-Augmented Generation (RAG) \citep{gao2023retrieval}, whereas tool responses are produced on the fly. As shown in Figure~\ref{fig:intro-timeout-mean}, existing PIC methods struggle to exploit these reuse opportunities and frequently cause agent timeouts.

Despite their success in RAG, PIC methods and their hybrid-model extensions \citep{liu2026hypic,liu2026linearkv} face two key challenges in long-horizon agents. \textbf{(1) Decontextualization.} Unlike independently prefilled chunks, the cache of \(T\) is generated after \(P_o\) and already encodes its influence in both the KV caches and recurrent states and this influence must be removed without an additional prefill. \textbf{(2) Recontextualization.} Existing methods place independently cached chunks before the user query and recompute a small subset of tokens to restore cross-chunk interactions, whereas the cache of \(T\) must be integrated after the prefilled \(P_n\), restoring the influence of \(P_n\) without full recomputation.\footnote{We use full recomputation and no reuse interchangeably, both denoting re-prefilling \(T\) after \(P_n\).}

To address these challenges, we propose~\mymethod, which migrates online tool caches across mutable contexts and rebuilds the states of hybrid models in a unified manner. Specifically, \mymethod transfers the cache of \(T\) from \(P_o\) to \(P_n\) by removing the influence of \(P_o\) and injecting that of \(P_n\) into the cached hidden states of \(T\), from which both the KV caches and the recurrent states are computed. To estimate prefix influence at a low cost, \mymethod approximates it along the mean hidden representation of each prefix and constructs steering vectors by projecting onto this direction. For decontextualization, \mymethod steers each cached token against the component of the mean response representation along \(P_o\), in proportion to its attention to \(P_o\), requiring no additional prefill. For recontextualization, \mymethod recomputes a few selected tokens per chunk under \(P_n\) and projects their representation shifts onto the direction of \(P_n\), yielding a steering vector for the remaining tokens. The adapted hidden states then rebuild both types of states, without separating \(T\) from \(P_o\) within the fixed-size recurrent states. \mymethod stays within 1.66\% of full recomputation in mean accuracy on both SWE-Bench Pro and BrowseComp-Plus, while outperforming LinearKV, the state-of-the-art PIC baseline, by up to 8.00\% in mean accuracy and reducing its agent timeout rate by up to 47.17\%.

\mymethod is also efficient. Since the steering vectors depend only on the prefix mean and attention mass, \mymethod maintains running prefix statistics instead of storing prefix hidden states, and obtains the attention mass from the existing attention computation. Moreover, unselected tokens are updated by steering without recomputing their outputs, yet still contribute to both types of states. On long tool responses, \mymethod recontextualizes \(1.46\times\) faster than the fastest PIC baseline, LinearKV with EPIC. Compared with its naive implementation, \mymethod further accelerates decontextualization by \(5.51\times\) and reduces evicted tokens by up to 27.9\%, achieving a GPU cache hit rate close to the upper bound.

\section{Background and Motivation}
\label{sec:motivation}
\subsection{Background}
\label{sec:motivation-background}

\paragraph{Hybrid Models}
Qwen3.5 \citep{qwen2026qwen35} and Qwen3.8 \citep{qwen2026qwen38} are hybrid models that interleave full attention layers with linear attention layers implemented by Gated DeltaNet (GDN) \citep{yang2025gated}. For each head, a full attention layer retains a token-indexed KV cache \(K_t=[k_1,\ldots,k_t]^\top\) and \(V_t=[v_1,\ldots,v_t]^\top\), whereas a GDN layer maintains fixed-size recurrent and convolution states. The recurrent state summarizes the prefix via
\begin{equation}
    S_t=\alpha_t\left(I-\beta_t k_tk_t^\top\right)S_{t-1}+u_t,
\end{equation}
where \(\alpha_t\) and \(\beta_t\) control state decay and updating, respectively, and \(u_t\) is a token-dependent outer-product update. The convolution state stores the most recent projected query, key, and value inputs for causal convolution. % Related work is discussed in Appendix~\ref{sec:related_work}.

\paragraph{Problem Formulation}
For a hybrid model, \(s(P)\) consists of the KV caches of full attention layers and the recurrent and convolution states of linear attention layers. We aim to design a cache capture method \(E\) and a reuse method \(R\). During the prefill of \(P_o \Vert T\), \(E\) captures a cache \(c_T = E(P_o, T)\) without additional prefill, subject to a GPU memory budget \(B\) for all retained caches. After compaction, \(R\) combines \(c_T\) with the prefilled \(s(P_n)\) to approximate full recomputation:
\begin{equation}
    \hat{s} = \underbrace{R\big(s(P_n),\, c_T\big)}_{\text{reuse}} \approx \underbrace{s(P_n \Vert T)}_{\text{full recomputation}},
    \label{eq:problem}
\end{equation}
where the total cost of \(E\) and \(R\) must remain below that of full recomputation, a non-trivial constraint since the cached states of \(T\) are entangled with \(P_o\) in both full and linear attention layers.

\subsection{Motivation}
\label{sec:motivation-motivation}

\begin{figure}[!htb]
    \centering
    \begin{subfigure}[b]{\linewidth}
        \centering
        \includegraphics[width=0.85\linewidth]{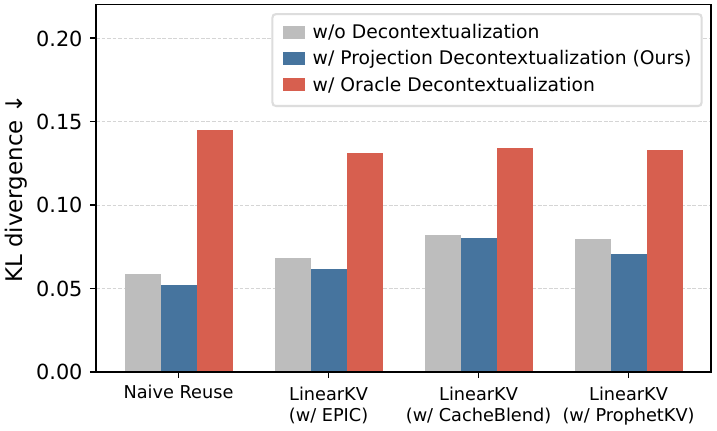}
        \caption{}
        \label{fig:motivation-decontext}
    \end{subfigure}
    
    \begin{subfigure}[b]{\linewidth}
        \centering
        \includegraphics[width=0.85\linewidth]{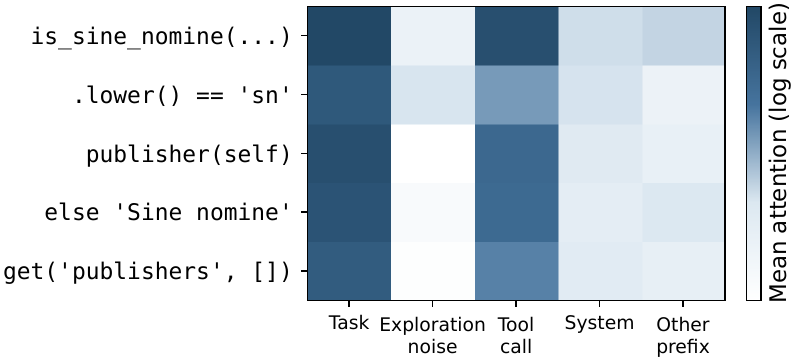}
        \caption{}
        \label{fig:motivation-attention}
    \end{subfigure}
    \caption{\textbf{(a)} Full-vocabulary KL divergence between the output distributions of full recomputation and those of the baseline methods under the same new prefix. \textbf{(b)} Attention map from selected code snippets in the tool response to the original-prefix tokens (grouped by semantic category) on a task from SWE-Bench Pro.}
    \label{fig:motivation-1}
\end{figure}

\paragraph{Decontextualization Is Challenging.}
We first examine whether removing the influence of the original prefix improves tool-cache reuse. Specifically, we consider an oracle decontextualization that prefills each tool response without any prefix (i.e., computing \(s(T)\)).
As shown in Figure~\ref{fig:motivation-decontext}, oracle decontextualization yields higher KL divergence than reusing the original caches across all methods, indicating that eliminating prefix influence alone does not ensure faithful reuse. A possible explanation is that the original prefix conditions tool representations on both highly related interaction history and task-relevant information that remains useful after compaction. In Figure~\ref{fig:motivation-attention}, the selected code snippets in the tool response attend more to the task requirements and the current tool call than to the exploration noise (e.g., irrelevant search results). This is consistent with the hypothesis that removing all prefix influence may also discard useful task conditioning, highlighting the challenge of reducing irrelevant contextual influence while preserving useful information.

\begin{figure}[!htb]
    \centering
    \begin{subfigure}[b]{\linewidth}
        \centering
        \includegraphics[width=0.9\linewidth]{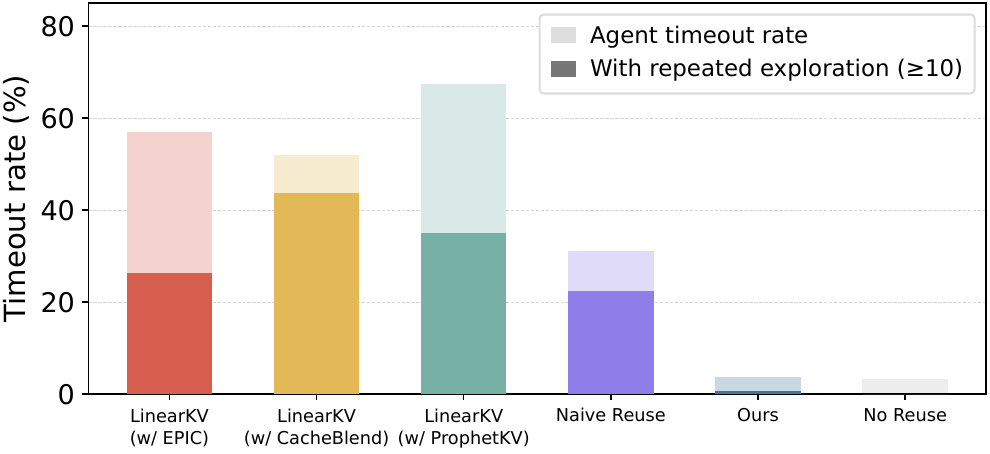}
        \caption{}
        \label{fig:motivation-timeout}
    \end{subfigure}
    
    \begin{subfigure}[b]{\linewidth}
        \centering
        \includegraphics[width=0.9\linewidth]{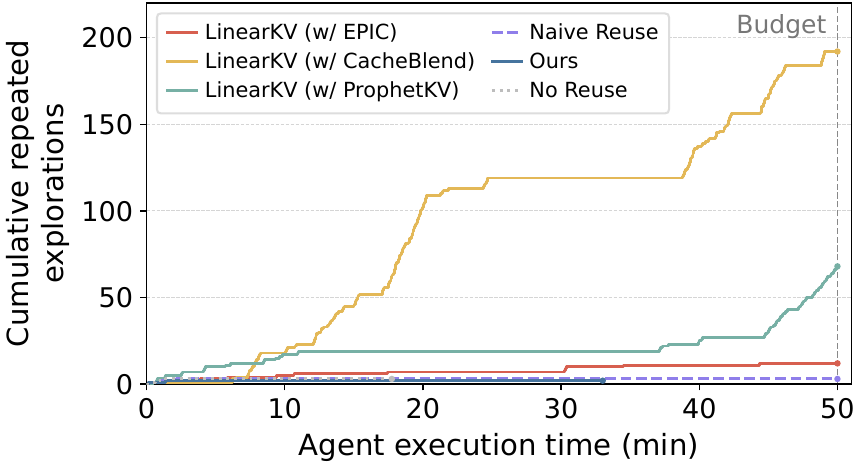}
        \caption{}
        \label{fig:motivation-timeout-case}
    \end{subfigure}
    \caption{Failure modes of tool-cache reuse (without decontextualization) on SWE-Bench Pro. Details of these cases are provided in Appendix~\ref{app:failure}. \textbf{(a)} Agent timeout rates under a 50-minute budget. Dark bars represent the timeout runs in which the agent retrieves the same tool response at least 10 times. \textbf{(b)} Cumulative number of repeated exploration turns.}
    \label{fig:motivation-2}
\end{figure}

\paragraph{Selective Recomputation Alone Is Insufficient.}
A natural question is then whether decontextualization can be omitted in favor of selective token recomputation alone, as in previous PIC methods.
As shown in Figure~\ref{fig:motivation-timeout}, LinearKV with EPIC, CacheBlend, and ProphetKV as selectors time out in 52.0\%--67.3\% of runs, compared with 3.3\% for full recomputation. Many timeout runs also repeatedly explore identical file contents. In the SWE-Bench Pro case in Figure~\ref{fig:motivation-timeout-case}, LinearKV with CacheBlend retrieves the same tool response 192 times before exhausting the 50-minute budget.
Consistent with the observations in AgentKVShift \citep{pandey2026agentkvshift}, these results suggest that unselected tokens retain substantial influence from the original prefix, which selective recomputation alone may not adequately correct. Combined with the oracle results, they indicate that neither removing all prefix influence nor relying solely on selective recomputation is sufficient. This motivates decontextualizing the cached representations of unselected tokens to reduce irrelevant prefix influence while preserving useful task conditioning, complementing selective recomputation.

\begin{figure}[!htb]
    \centering
    \includegraphics[width=1.0\linewidth]{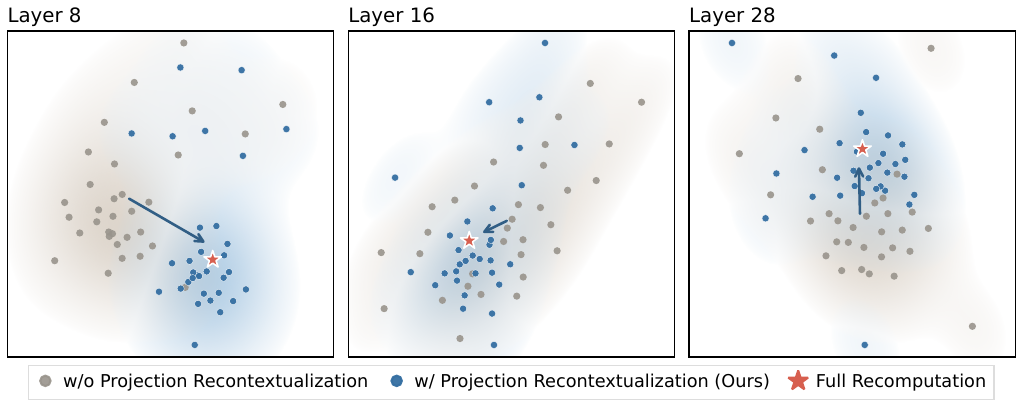}
    \caption{UMAP visualization of the mean hidden-state errors of cached tool responses at different layers of Qwen3.5-9B, relative to full recomputation (in red star, i.e., zero error). Gray and blue points denote errors without and with projection-based recontextualization, respectively (both with projection-based decontextualization and 20\% selective recomputation), and arrows indicate the resulting shift.}
    \label{fig:motivation-3}
\end{figure}

\paragraph{Projection Steering Improves Cache Reuse.}
Given the effectiveness of projection-based decontextualization in Figure~\ref{fig:motivation-decontext}, we start from the resulting caches and examine whether projection steering can further recontextualize them toward the new prefix. As shown in Figure~\ref{fig:motivation-3}, projection steering consistently brings the cached hidden states closer to full recomputation.

Furthermore, \mymethod, which incorporates projection steering, achieves the lowest KL divergence and state deviations among all methods in Table~\ref{tab:motivation-proxy}, indicating that it approximates full recomputation more faithfully than existing methods.

\begin{table}[!htb]
\centering
\resizebox{\linewidth}{!}{%
    \begin{tabular}{lcccc}
    \toprule
    Methods & KL ($\downarrow$)
    & \(\Delta_K\) ($\downarrow$)
    & \(\Delta_V\) ($\downarrow$)
    & \(\Delta_S\) ($\downarrow$) \\
    \midrule
    Naive Reuse
    & \showdiff{0.0589}{0.0413}
    & \showdiff{0.4767}{0.0332}
    & \showdiff{0.4360}{0.0300}
    & \showdiff{0.3729}{0.1624} \\
    \makecell[l]{LinearKV\\[2pt]\quad (w/ EPIC)}
    & \showdiff{0.0682}{0.0506}
    & \showdiff{0.4740}{0.0305}
    & \showdiff{0.4353}{0.0293}
    & \showdiff{0.5739}{0.3634} \\
    \makecell[l]{LinearKV\\[2pt]\quad (w/ CacheBlend)}
    & \showdiff{0.0821}{0.0645}
    & \showdiff{0.5230}{0.0795}
    & \showdiff{0.4840}{0.0780}
    & \showdiff{0.5302}{0.3197} \\
    \makecell[l]{LinearKV\\[2pt]\quad (w/ ProphetKV)}
    & \showdiff{0.0798}{0.0622}
    & \showdiff{0.6004}{0.1569}
    & \showdiff{0.5697}{0.1637}
    & \showdiff{0.5486}{0.3381} \\
    \mymethod
    & 0.0176 & 0.4435 & 0.4060 & 0.2105 \\
    \bottomrule
    \end{tabular}%
}
\caption{Comparison of tool-cache reuse methods in terms of full-vocabulary KL divergence and relative deviations in K/V, and GDN recurrent states (S), using full recomputation as the reference. \textcolor{red}{Values} in brackets denote the absolute gaps relative to \mymethod.}
\label{tab:motivation-proxy}
\end{table}

\section{Method}
\label{sec:method}
\begin{figure}[!htb]
    \centering
    \includegraphics[width=1.0\linewidth]{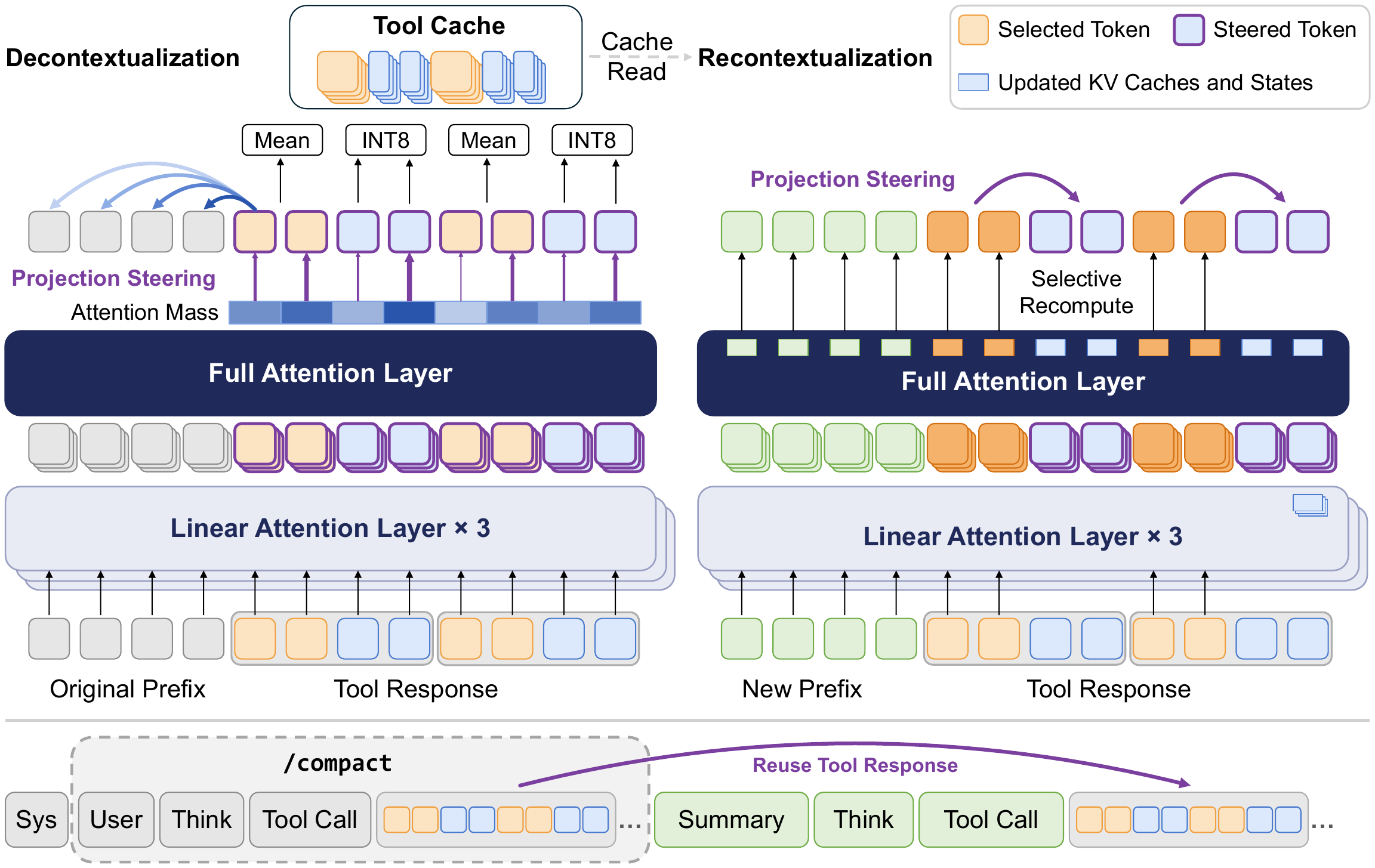}
    \caption{Overview of \mymethod.}
    \label{fig:method}
\end{figure}

\subsection{Overview}
\label{sec:overview}

As illustrated in Figure~\ref{fig:method}, \mymethod caches and steers the hidden states (i.e., the residual stream) of \(T\), rather than the KV caches and recurrent states derived from them as in previous methods~\citep{liu2026hypic,liu2026linearkv}. Let \(h_t^\ell \in \mathbb{R}^d\) denote the hidden state of token \(t\) at the output of layer \(\ell\) in an \(L\)-layer model. Steering at this level adapts full and linear attention layers in a unified manner, and avoids disentangling \(T\) from \(P_o\) within the fixed-size recurrent state (Section~\ref{sec:motivation}), since hidden states remain token-indexed. Both stages build on a shared operation, termed projection-based steering. For a prefix \(P\), we take its mean hidden representation \(\mu^\ell(P) = \frac{1}{|P|}\sum_{t \in P} h_t^\ell\) as the prefix direction at layer \(\ell\), with \(\mu_o^\ell = \mu^\ell(P_o)\) and \(\mu_n^\ell = \mu^\ell(P_n)\). The projection of \(x \in \mathbb{R}^d\) onto \(\mu\) is
\begin{equation}
  \Pi_{\mu}(x) = \frac{x^{\top}\mu}{\|\mu\|_2^2}\,\mu,
  \label{eq:projection}
\end{equation}
where \(x\) is the mean representation of \(T\) in decontextualization and the representation shift of recomputed tokens in recontextualization.

\paragraph{Decontextualization}
During the prefill of \(P_o \Vert T\), \(E\) reduces the influence of \(P_o\) on the hidden states of \(T\). Since \(P_o\) may also carry task conditioning that remains useful after compaction (Section~\ref{sec:motivation-motivation}), \(E\) removes only the component of the mean representation of \(T\) along \(\mu_o^\ell\), distributed across tokens by their attention to \(P_o\):
\begin{equation}
  \tilde{h}_t^\ell = h_t^\ell - \lambda\, a_t^\ell\, \Pi_{\mu_o^\ell}\big(\bar{h}_T^\ell\big),
  \label{eq:decontext}
\end{equation}
where \(\bar{h}_T^\ell = \frac{1}{|T|}\sum_{t \in T} h_t^\ell\), \(a_t^\ell \in [0, 1]\) is the head-averaged attention mass that token \(t\) assigns to \(P_o\), and \(\lambda \in [0, 1]\) controls the decontextualization strength. Since linear attention layers lack explicit attention weights, they take \(a_t^\ell\) from the nearest subsequent full attention layer. Intuitively, the projection estimates the prefix component shared by the tokens of \(T\), while \(a_t^\ell\) assigns larger corrections to tokens that rely more on \(P_o\).

\paragraph{Recontextualization}
\(R\) adapts \(c_T\) to \(P_n\) and rebuilds the state of \(T\) on top of \(s(P_n)\). We partition \(T\) into consecutive chunks \(T_1 \Vert \cdots \Vert T_M\) of size \(w\), and recompute the leading \(\lceil r |T_j| \rceil\) tokens \(\Omega_j\) of each chunk \(T_j\) under \(P_n\), yielding \(\hat{h}_t^\ell\), where \(r \in (0, 1]\) is the recomputation ratio. Their mean shift from the cached representations,
\begin{equation}
  \delta_j^\ell = \frac{1}{|\Omega_j|}\sum_{t \in \Omega_j}\big(\hat{h}_t^\ell - \tilde{h}_t^\ell\big),
  \label{eq:shift}
\end{equation}
measures how \(P_n\) changes the representations within \(T_j\). Projecting it onto \(\mu_n^\ell\) yields a steering vector shared by all unselected tokens \(t \in T_j \setminus \Omega_j\):
\begin{equation}
  \hat{h}_t^\ell = \tilde{h}_t^\ell + \Pi_{\mu_n^\ell}\big(\delta_j^\ell\big).
  \label{eq:recontext}
\end{equation}
Since \(\delta_j^\ell\) is estimated from only a few tokens, the projection may also reduce variations specific to them. Unlike previous PIC methods, which reuse the cached states of unselected tokens unchanged, \(R\) further adapts them through steering. We provide a detailed theoretical analysis in Appendix~\ref{app:theory}.

\subsection{System Design}
\label{sec:system}

We implement \mymethod based on vLLM~\citep{kwon2023efficient} and optimize it in two aspects: efficiency (its overhead must remain below the prefill computation saved through reuse) and GPU memory (its cached hidden states must fit within the budget \(B\)).

\paragraph{Efficiency}
Apart from the original prefill, \mymethod requires only a sparse replay of \(T\), with three optimizations. (1)~\textbf{Online prefix statistics.} We maintain per-layer running sums of hidden states for each request, so that \(\mu^\ell(P)\) is available at any time without storing prefix hidden states. (2)~\textbf{Attention mass as a by-product.} We obtain \(a_t^\ell\) from the log-sum-exp values of the existing full attention computation, without materializing attention weights. (3)~\textbf{Sparse replay.} For unselected tokens, \(R\) executes only the operations that write KV caches and recurrent states, skipping query projections, output gates, attention outputs, and feed-forward networks. Details are provided in Appendix~\ref{app:efficiency}.

\paragraph{GPU Memory}
To fit within the budget \(B\), \(c_T\) stores only what the reuse method \(R\) needs. Since \(R\) recomputes the selected tokens, \(c_T\) stores hidden states only for unselected tokens, together with the mean cached representation of the selected tokens in each chunk. These hidden states are further quantized to INT8 \citep{dettmers2022gpt3}, and entries in \(\mathcal{T}_{\text{cache}}\) are evicted in LRU order to satisfy the budget \(B\). Details are provided in Appendix~\ref{app:memory}.

\begin{table*}[!htb]
  \centering
  \resizebox{\linewidth}{!}{%
    \begin{tabular}{lcccccccc}
      \toprule
      \multirow{2}{*}{Methods}
        & \multicolumn{4}{c}{Pi}
        & \multicolumn{4}{c}{Codex} \\
      \cmidrule(lr){2-5}\cmidrule(lr){6-9}
        & \makecell{Mean \\ Accuracy (\(\uparrow\))}
        & \makecell{Pass@3\\(\(\uparrow\))}
        & \makecell{Timeout \\ Rate (\(\downarrow\))}
        & \makecell{Tokens per \\ Success (\(\downarrow\))}
        & \makecell{Mean \\ Accuracy (\(\uparrow\))}
        & \makecell{Pass@3\\(\(\uparrow\))}
        & \makecell{Timeout \\ Rate (\(\downarrow\))}
        & \makecell{Tokens per \\ Success (\(\downarrow\))} \\
      \midrule
      No Reuse (upper bound)
        & 19.67 & 33 & 3.33 & 8.36M
        & 21.00 & 35 & 64.33 & 42.45M \\
      Naive Reuse (lower bound)
        & 16.00 & 28 & 31.00 & 30.62M
        & 20.00 & 36 & 91.67 & 57.60M \\
      \midrule
      LinearKV (w/ CacheBlend)
        & 15.00 & 30 & 51.84 & 40.34M
        & 11.33 & 21 & 90.00 & 90.47M \\
      LinearKV (w/ EPIC)
        & 14.67 & 30 & 57.00 & 24.26M
        & 11.33 & 20 & \underline{89.00} & 91.07M \\
      LinearKV (w/ ProphetKV)
        & 9.33 & 23 & 67.33 & 35.68M
        & 11.67 & 20 & 94.67 & 67.98M \\
      \midrule
      \mymethod (\(w=256\))
        & \underline{17.33} & \underline{33}
        & \textbf{3.67} & \underline{11.60M}
        & \underline{14.33} & \underline{26}
        & \textbf{73.00} & \underline{56.37M} \\
      \mymethod (\(w=1024\))
        & \textbf{19.00} & \textbf{35}
        & \underline{4.67} & \textbf{8.26M}
        & \textbf{19.67} & \textbf{34}
        & \textbf{73.00} & \textbf{42.75M} \\
      \bottomrule
    \end{tabular}%
  }
  \caption{Performance on SWE-Bench Pro with Qwen3.5-9B evaluated in Pi and Codex under a recomputation ratio of 20\% (\(r=0.2\)). For \mymethod, \(w\) denotes the chunk size.}
  \label{tab:exp-main-swe}
\end{table*}

\section{Experiments}
\label{sec:experiments}
\subsection{Experimental Setups}
\label{sec:exp-setups}

\paragraph{Implementation}
We implement \mymethod based on vLLM v0.27.1 and conduct all experiments on a single 80 GB NVIDIA A100 GPU. We adopt two coding agents, Pi v0.84.2 and Codex v0.146.0, both powered by Qwen3.5-9B, and further evaluate our method with a larger and more recent Qwen model, Qwen3.8-27B.\footnote{We also explored hybrid models from other families (e.g., OLMo-Hybrid-7B~\citep{merrill2026olmo} and Nemotron-3-Nano-4B~\citep{blakeman2025nemotron}) in preliminary experiments, but excluded them as they perform considerably worse than Qwen3.5-9B even under full recomputation.} Unless otherwise specified, we use 4 concurrent requests with a 32 GB tool cache budget for Qwen3.5-9B, and a single request with an 8 GB budget for Qwen3.8-27B.

\paragraph{Baselines}
We compare our method with full recomputation (i.e., no reuse) as the upper bound, naive reuse as the lower bound, and LinearKV~\citep{liu2026linearkv} equipped with three selectors: EPIC~\citep{hu2024epic}, CacheBlend~\citep{yao2025cacheblend}, and ProphetKV~\citep{wang2026prophetkv}. For naive reuse, following previous work~\citep{yao2025cacheblend,he2025let}, we remove the RoPE~\citep{su2024roformer} applied at the original positions and reapply it at the new positions.

\paragraph{Benchmarks}
We evaluate our method in two agentic scenarios: coding and deep research. For coding, we use SWE-Bench Pro~\citep{deng2025swe}, which contains real-world software engineering tasks requiring multi-file changes. For deep research, we use BrowseComp-Plus~\citep{chen2026browsecomp}, which contains complex questions requiring iterative retrieval and reasoning over a fixed web corpus. Due to constrained computational resources, we randomly sample 100 tasks from each benchmark and conduct three independent runs per task with different random seeds. All evaluations are performed with the Harbor framework~\citep{harbor2026harbor}, with detailed evaluation settings and more results provided in Appendix~\ref{app:setups} and Appendix~\ref{app:more-results}, respectively.

\paragraph{Metrics}
We report Mean Accuracy (i.e., the average success rate over trials) and Pass@3 (i.e., the proportion of tasks solved in at least one of three trials). Additionally, we report the Agent Timeout Rate, defined as the proportion of runs in which the agent exceeds its time budget,\footnote{The time budgets are set to 50 and 30 minutes for SWE-Bench Pro and BrowseComp-Plus, respectively.} which indicates whether tool reuse disrupts agent execution, as insufficient context adaptation can degrade agent behavior (e.g., repeated exploration) and exhaust the budget. Similarly, we report Tokens per Success, defined as the average token cost of each success, accounting for the input and output tokens consumed across all trials. A fairer and more direct comparison of efficiency across methods is provided in Section~\ref{sec:exp-efficiency}.

\subsection{Main Results}
\label{sec:exp-main}

\begin{table*}[!htb]
  \centering
  \resizebox{\linewidth}{!}{%
    \begin{tabular}{lcccccccc}
      \toprule
      \multirow{2}{*}{Methods}
        & \multicolumn{4}{c}{Pi}
        & \multicolumn{4}{c}{Codex} \\
      \cmidrule(lr){2-5}\cmidrule(lr){6-9}
        & \makecell{Mean \\ Accuracy (\(\uparrow\))}
        & \makecell{Pass@3\\(\(\uparrow\))}
        & \makecell{Timeout \\ Rate (\(\downarrow\))}
        & \makecell{Tokens per \\ Success (\(\downarrow\))}
        & \makecell{Mean \\ Accuracy (\(\uparrow\))}
        & \makecell{Pass@3\\(\(\uparrow\))}
        & \makecell{Timeout \\ Rate (\(\downarrow\))}
        & \makecell{Tokens per \\ Success (\(\downarrow\))} \\
      \midrule
      No Reuse (upper bound)
        & 23.00 & 42 & 10.67 & 8.76M
        & 30.33 & 45 & 0.33 & 8.27M \\
      Naive Reuse (lower bound)
        & 19.67 & 34 & 32.67 & 9.98M
        & 27.00 & 40 & 1.67 & 12.51M \\
      \midrule
      LinearKV (w/ CacheBlend)
        & 15.00 & 26 & 79.00 & 7.22M
        & 25.00 & 39 & \underline{1.33} & 11.73M \\
      LinearKV (w/ EPIC)
        & 16.67 & 30 & 71.67 & \underline{5.83M}
        & \underline{27.33} & \textbf{43} & 3.00 & 11.63M \\
      LinearKV (w/ ProphetKV)
        & 18.67 & 31 & 72.00 & \textbf{5.03M}
        & 25.67 & 41 & 15.33 & 13.23M \\
      \midrule
      \mymethod (\(w=256\))
        & \underline{20.67} & \underline{34}
        & \underline{36.67} & 8.08M
        & \textbf{28.67} & \underline{42}
        & \textbf{0.67} & \underline{8.95M} \\
      \mymethod (\(w=1024\))
        & \textbf{22.67} & \textbf{38}
        & \textbf{36.33} & 7.25M
        & 27.00 & 40 & 29.00 & \textbf{4.94M} \\
      \bottomrule
    \end{tabular}%
  }
  \caption{Performance on BrowseComp-Plus with Qwen3.5-9B evaluated in Pi and Codex under a recomputation ratio of 20\% (\(r=0.2\)). For \mymethod, \(w\) denotes the chunk size.}
  \label{tab:exp-main-bcp}
\end{table*}

\paragraph{SWE-Bench Pro}

We highlight our key findings on SWE-Bench Pro (Table~\ref{tab:exp-main-swe}) as follows:

\textbf{(1) Naive reuse serves as a strong baseline, whereas existing PIC methods even underperform it.}
By removing RoPE from the cached keys and reapplying it at the new positions, naive reuse already corrects the positional mismatch in full attention layers, and outperforms all existing PIC methods in mean accuracy on both agents, by up to 8.33\% with Codex. A possible explanation is that these methods do not correct the states of linear attention layers, suggesting that such correction is critical for tool reuse in hybrid models.

\textbf{(2) \mymethod nearly matches full recomputation across both agents.}
With chunk size \(w=1024\), \mymethod achieves a mean accuracy only 0.67\% and 1.33\% lower than full recomputation with Pi and Codex, respectively, and even improves Pass@3 by 2\% with Pi. Meanwhile, it surpasses LinearKV with its strongest selector by 4.00\% and 8.00\% with Pi and Codex, respectively, and still outperforms LinearKV regardless of the selector even with a smaller chunk size of \(w=256\).

\textbf{(3) \mymethod causes far less disruption to agent execution, thereby reducing the token cost per success.}
With Pi, \mymethod keeps the timeout rate comparable to that of full recomputation, whereas naive reuse and LinearKV yield rates over 26\% and 47\% higher, respectively.
With Codex, although timeouts are frequent even under full recomputation due to its more complex harness and the larger toolset of SWE-Bench Pro, \mymethod still reduces the timeout rate by 16.00\%--21.67\% compared with naive reuse and LinearKV.
Therefore, \mymethod with \(w=1024\) achieves a token cost per success comparable to full recomputation, while reducing it by up to 79.5\% with Pi and 53.1\% with Codex compared with naive reuse and LinearKV.

\paragraph{BrowseComp-Plus}

We highlight our key findings on BrowseComp-Plus under the same setting (Table~\ref{tab:exp-main-bcp}) and with the larger Qwen3.8-27B using Pi (Table~\ref{tab:exp-scaling-bcp}) as follows:

\textbf{(1) With an appropriate chunk size, \mymethod outperforms existing PIC methods across both agents.}
With Pi, \mymethod with \(w=1024\) surpasses the state-of-the-art baseline, LinearKV with ProphetKV, by 4.00\% in mean accuracy and 7\% in Pass@3, while nearly matching full recomputation. With Codex, \mymethod with \(w=256\) achieves the highest mean accuracy among all reuse methods, only 1.66\% lower than full recomputation, indicating that the more suitable chunk size varies across agents (analyzed in Appendix~\ref{app:exp-chunk}).

\textbf{(2) \mymethod substantially reduces agent timeouts compared with existing PIC methods.}
With Pi, \mymethod roughly halves the timeout rate of LinearKV under both chunk sizes. With Codex, \mymethod with \(w=256\) keeps the timeout rate close to that of full recomputation (0.67\% vs.\ 0.33\%), whereas LinearKV with ProphetKV suffers from a considerably higher rate of 15.33\%. However, a larger chunk size of \(w=1024\) raises the timeout rate to 29.00\%, a gap that persists across recomputation ratios (see Appendix~\ref{app:exp-ratio}), suggesting that overly coarse steering may disrupt agent behavior in Codex. Meanwhile, \mymethod with \(w=1024\) reduces the tokens per success by 17.2\% compared with full recomputation with Pi, and \mymethod with \(w=256\) reduces it by up to 32.4\% compared with LinearKV with Codex.

\textbf{(3) The advantages of \mymethod persist when scaling to a larger model.}
With Qwen3.8-27B, \mymethod achieves the highest mean accuracy of 38.33\% and the highest Pass@3 of 57\% among all methods, even surpassing full recomputation. Meanwhile, \mymethod maintains a timeout rate comparable to that of full recomputation, whereas LinearKV with CacheBlend and ProphetKV increases it by 17.33\% and 17.66\% over \mymethod, respectively. Moreover, \mymethod reduces the tokens per success by 8.9\% compared with full recomputation.

\begin{figure*}[!htb]
    \begin{subfigure}[b]{0.3\linewidth}
        \centering
        \includegraphics[width=\linewidth]{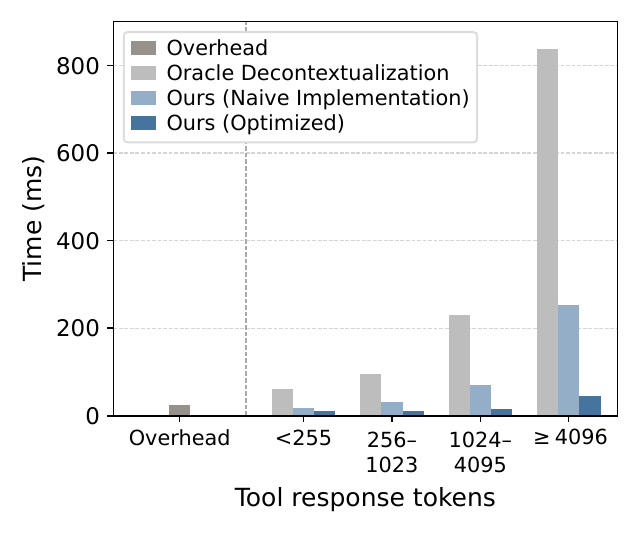}
        \caption{}
    \end{subfigure}
    \hspace{0.01\linewidth}
    \begin{subfigure}[b]{0.3\linewidth}
        \centering
        \includegraphics[width=\linewidth]{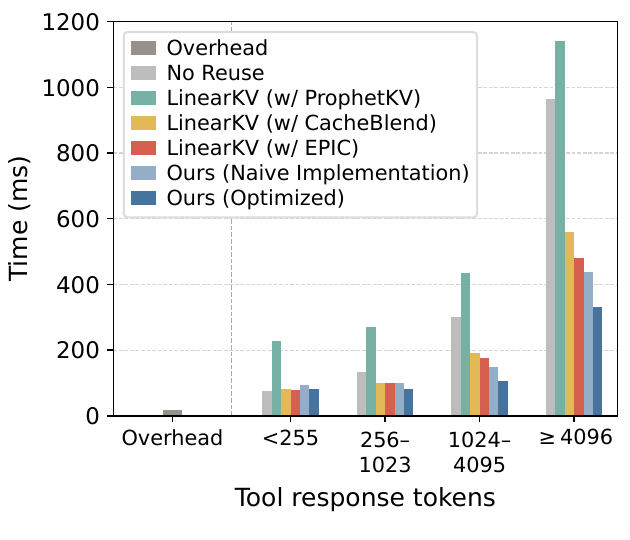}
        \caption{}
    \end{subfigure}
    \hspace{0.01\linewidth}
    \begin{subfigure}[b]{0.3\linewidth}
        \centering
        \includegraphics[width=\linewidth]{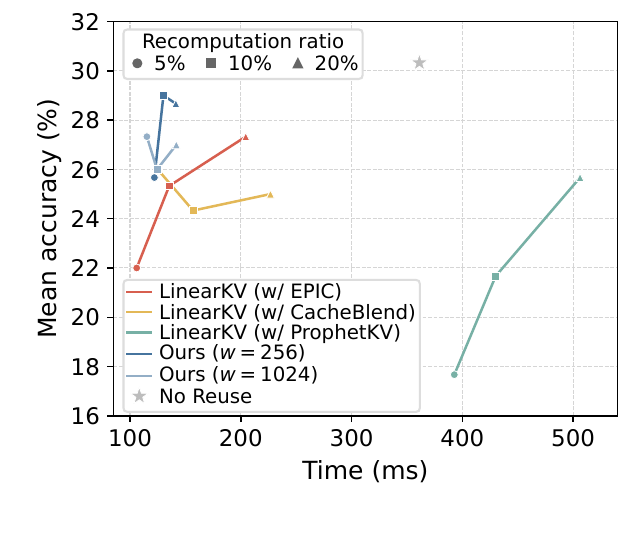}
        \caption{}
    \end{subfigure}

    \caption{\textbf{(a)} Decontextualization and \textbf{(b)} recontextualization latency of \mymethod with and without the optimizations, compared with the baselines (oracle decontextualization serves only as a latency reference). Overhead denotes the cost of maintaining online prefix statistics, which is marginal and shared by different tool reuses within the same request. \textbf{(c)} Mean accuracy vs. average recontextualization latency.}
    \label{fig:efficiency}
\end{figure*}

\subsection{Efficiency Optimization}
\label{sec:exp-efficiency}

To evaluate efficiency, we randomly sample 200 trajectories from the No Reuse runs in our main SWE-Bench Pro results, following the real distribution of tool response lengths, and replay them with all methods. Unlike end-to-end evaluation, replay excludes environment noise (e.g., dependency installation, tool execution, and network latency) and prevents baselines such as LinearKV from falling into repeated exploration and timeouts, which would otherwise bias the comparison.

As shown in Figure~\ref{fig:efficiency}, for tool responses with at least 4096 tokens, obtaining the attention mass as a by-product reduces the decontextualization latency of \mymethod from 251.85~ms to 45.74~ms, which is \(5.51\times\) and \(18.32\times\) faster than its naive implementation and oracle decontextualization\footnote{It underperforms reuse without decontextualization (Figure~\ref{fig:motivation-decontext}) and serves only as a latency reference.}, respectively.
On these responses, sparse replay reduces the recontextualization latency from 437.50~ms to 330.53~ms, \(1.46\times\) faster than the fastest baseline, LinearKV with EPIC.
In contrast, LinearKV with ProphetKV is even slower than No Reuse, since probing with the user query, which typically contains the full task description in agentic scenarios, accounts for 37\%--49\% of its latency.
Moreover, as the response length increases, the decontextualization and recontextualization latencies of \mymethod grow by only \(4.61\times\) and \(3.98\times\), compared with \(13.68\times\) and \(12.91\times\) for oracle and No Reuse, respectively, making \mymethod well suited to agentic scenarios dominated by long tool responses.

\subsection{GPU Memory Optimization}
\label{sec:exp-memory}

Following the setup in Section~\ref{sec:exp-efficiency}, we define the opportunity hit rate as the fraction of tool-response token reuse opportunities that are cache hits rather than eviction misses under a fixed GPU memory budget, where a higher rate indicates more effective GPU memory management.

As shown in Figure~\ref{fig:memory-8g}, under an 8 GB budget, our optimized method achieves an average opportunity hit rate of 96.31\%, closely approaching the 96.50\% achieved by the baseline caching both KV and recurrent states, which serves as our upper bound. By allocating prefix statistics on demand in host memory, our method frees GPU memory for reusable tool representations. Compared to our naive implementation, these optimizations reduce cumulative evicted tokens by 27.9\% and 8.5\% under the 4 GB and 8 GB budgets, respectively, suggesting that they are particularly effective at mitigating memory pressure under tighter budgets.

\section{Related Work}
\label{sec:related_work}
Most Position-Independent Caching (PIC) methods~\citep{yao2025cacheblend,liu2026hypic} reuse context-free chunk caches and recompute only selected tokens, while KV offset correction methods~\citep{ye2026kvcomm,pandey2026agentkvshift} cannot be applied to hybrid models. In contrast, \mymethod migrates prefix-conditioned tool caches by adapting the hidden states of all tokens, rebuilding both KV caches and recurrent states. Extended related work are provided in Appendix~\ref{app:more-related}.

\section{Conclusion}
\label{sec:conclusion}
We study tool-cache reuse in long-horizon agents, where context compaction makes identical tool responses reappear after new prefixes. We propose \mymethod, which recontextualizes cached tool responses via projection-based hidden-state steering for both KV caches and hybrid-model recurrent states. On SWE-Bench Pro and BrowseComp-Plus, \mymethod nearly matches full recomputation, outperforms existing PIC methods with substantially fewer timeouts, and remains efficient in latency and GPU memory.

\section*{Limitations}
\label{sec:limitations}
\mymethod reuses a tool response when it reappears verbatim in the context. Such repeated responses already account for a large fraction of tool calls in practice. Beyond exact repetitions, near-duplicate tool responses (e.g., a file re-read after a minor edit) may offer additional reuse opportunities. We leave extending \mymethod to such content for future work. Moreover, \mymethod keeps the cached tool responses in GPU memory under a fixed budget. Our memory optimizations already achieve an opportunity hit rate very close to the upper bound. Still, \mymethod is orthogonal to hierarchical cache storage that offloads caches to host memory or disk, which could further increase the cache capacity for even longer agent trajectories.


\bibliography{custom}

\appendix
\section{Extended Related Work}
\label{app:more-related}

\paragraph{Position-Independent Caching (PIC)}
Existing PIC methods reuse precomputed chunk caches and mainly differ in which tokens they recompute to restore cross-chunk interactions. EPIC~\citep{hu2024epic} recomputes the leading tokens of each chunk to mitigate the attention sink~\citep{xiao2024efficient}. CacheBlend~\citep{yao2025cacheblend} selects tokens based on key deviations, and ProphetKV~\citep{wang2026prophetkv} prioritizes tokens relevant to the user query. For hybrid models, HYPIC~\citep{liu2026hypic} and LinearKV~\citep{liu2026linearkv} further compose or initialize the recurrent states of linear attention layers from cached segments, while still recomputing a subset of tokens to repair the full attention layers. However, most of these methods reuse caches encoded without any preceding context and leave the caches of unselected tokens unchanged. In contrast, \mymethod migrates tool caches that are produced during agent execution and already conditioned on the original prefix to the new context. It removes the influence of the original prefix and adapts the representations of all tokens, including unselected ones.

\paragraph{Steering Vectors and Representation Correction}
Steering vectors shift intermediate activations at inference time to control model behavior. They are typically derived from contrastive prompts~\citep{turner2023steering,rimsky2024steering} or in-context demonstrations~\citep{liu2023context,hendel2023context}, and are added to the residual stream or to the KV cache~\citep{belitsky2025kv}. While these methods steer what a model generates, \mymethod uses steering only as a means to migrate cached representations across contexts. Closer to our work, KVCOMM~\citep{ye2026kvcomm} and AgentKVShift~\citep{pandey2026agentkvshift} correct reused KV caches with estimated offsets: KVCOMM interpolates offsets observed in previous requests, while AgentKVShift, the most related work, estimates a shared offset from a few recomputed probe tokens. However, both methods estimate offsets directly on KV caches and thus cannot be applied to hybrid models, whose linear attention layers expose no token-level KV caches. In contrast, \mymethod explicitly decomposes cross-context migration into attenuating the influence of the original prefix without an additional prefill and restoring that of the new prefix. Moreover, since \mymethod operates on token-level hidden states, it rebuilds the KV caches and the recurrent states in a unified manner, without requiring the fixed-size recurrent states to be decomposed by token.

% ===== Details of Experimental Setups =====
\section{Details of Experimental Setups}
\label{app:setups}

\paragraph{BrowseComp-Plus Setups}
To support evaluation on BrowseComp-Plus through Harbor, we make the following modifications. We provide bash commands that access the \texttt{search} and \texttt{get\_document} tools through an MCP server, allowing at most 100 tool calls in total per task. Each search returns five document snippets, each with up to 512 tokens. For simplicity, we use BM25~\citep{robertson1993okapi} as the retriever. To verify the final answers, we adopt GPT-5.6 Luna as the judge while retaining the official judging prompt and correctness criterion.

\paragraph{Models and Coding Agents Setups}
Unless otherwise specified, we set the reasoning effort to medium, the context window to 256K tokens, and the compaction threshold to 32K tokens. Additionally, we follow the recommended decoding settings for thinking mode, with temperature 0.6, top-p 0.95, and top-k 20. The decontextualization strength \(\lambda\) is set to 0.1.

% ===== Details of System Design =====

\section{Details of System Design}
\label{app:system}

\subsection{Preprocessing Tool Responses}
\label{app:preprocess-tools}
For each request, we identify the tool responses in the prompt based on the tool messages in the conversation. We exclude the metadata (i.e., output headers prepended to each tool response) added by the specific agent harness (e.g., execution time), which may differ across repeated tool calls even when the tool outputs are identical. For example, Codex adds an output header containing a chunk ID, wall-clock execution time, process exit status, and the original token count, followed by an \texttt{Output:} marker.

\subsection{Efficiency}
\label{app:efficiency}

\paragraph{Online Prefix Statistics}
Both the capture method \(E\) (i.e., decontextualization) and the reuse method \(R\) (i.e., recontextualization) require the prefix direction \(\mu^\ell(P)\) of the current prefix \(P\). To make it available at any time (instead of recomputing it from the hidden states of all prefix tokens), we maintain the prefix statistics of each request, which consist of the per-layer sums \(\sum_{t \in P} h_t^\ell\) for \(\ell = 1, \dots, L-1\) and the token count \(|P|\). These statistics are updated online with the layer outputs at each prefill and decoding step, as well as with \(\hat{h}_t^\ell\) at each layer of \(R\). Therefore, whenever \(T\) is captured or reused, \(\mu_o^\ell\) or \(\mu_n^\ell\) is obtained by a single division. Moreover, the prefix statistics have a constant size of \((L-1)d\) values per request regardless of the prefix length, whereas storing the hidden states of all prefix tokens would require \((L-1)|P|d\) values that grow linearly with \(|P|\). Furthermore, since hybrid models resume from the prefix cache only at positions where the GDN states are checkpointed, we checkpoint the prefix statistics at the same positions in host (CPU) memory, each taking only \((L-1)d\) values. Therefore, when a request hits the prefix cache, it restores the prefix statistics checkpointed at the same position as its cached states.

\paragraph{Attention Mass as a By-Product}
Computing \(a_t^\ell\) in Equation~\ref{eq:decontext} requires the attention weights of each token in \(T\) over \(P_o\). However, FlashAttention~\citep{dao2022flashattention,dao2024flashattention} only returns the attention outputs and their log-sum-exp (LSE) values. To avoid an additional pass over the attention scores, the capture method \(E\) replaces the attention for the queries in \(T\) at each full attention layer with Algorithm~\ref{alg:attention_mass} during the prefill of \(P_o \| T\). Specifically, we split the attention into a non-causal call over \(P_o\) and a causal call over \(T\), and merge their outputs by their LSE values, which is mathematically equivalent to standard attention. The merge weight of the first call is exactly the attention mass on \(P_o\), so \(a_t^\ell\) is obtained as a by-product while \(o_t\) is passed to the subsequent layers as usual.
Once \(T\) is fully processed and \(\bar{h}_T^\ell\) becomes available, Equation~\ref{eq:decontext} is applied to the historical cache \(c_T\) captured from \(T\) as a one-time computation. Consequently, future reuses of \(c_T\) incur no additional decontextualization cost.

\begin{algorithm}[!htb]
\caption{Attention mass on \(P_o\) at a full attention layer \(\ell\) during the prefill of \(P_o \| T\).}
\label{alg:attention_mass}
\begin{algorithmic}[1]
\Require Queries \(q_{t,i}\) of \(t \in T\) for heads \(i = 1, \dots, H\); keys and values of \(P_o \| T\)
\Ensure Attention output \(o_t\) and attention mass \(a_t^\ell\) for \(t \in T\)
\State \((o^{P_o}_{t,i}, \mathrm{LSE}^{P_o}_{t,i}) \gets \textsc{Attn}(q_{t,i}, P_o)\) \Comment{non-causal}
\State \((o^{T}_{t,i}, \mathrm{LSE}^{T}_{t,i}) \gets \textsc{Attn}(q_{t,i}, T)\) \Comment{causal}
\State \(\mathrm{LSE}_{t,i} \gets \log\big(\exp(\mathrm{LSE}^{P_o}_{t,i}) + \exp(\mathrm{LSE}^{T}_{t,i})\big)\)
\State \(m_{t,i} \gets \exp\big(\mathrm{LSE}^{P_o}_{t,i} - \mathrm{LSE}_{t,i}\big)\) \Comment{attention mass on \(P_o\)}
\State \(o_{t,i} \gets m_{t,i}\, o^{P_o}_{t,i} + (1 - m_{t,i})\, o^{T}_{t,i}\)
\State \(a_t^\ell \gets \frac{1}{H}\sum_{i=1}^{H} m_{t,i}\)
\State \Return \(o_t, a_t^\ell\)
\end{algorithmic}
\end{algorithm}

\paragraph{Sparse Replay}
Since the historical cache \(c_T\) stores hidden states rather than KV caches or recurrent states, the reuse method \(R\) rebuilds the states of \(T\) on top of \(s(P_n)\) by replaying \(T\) layer by layer from its token embeddings, as described in Algorithm~\ref{alg:sparse_replay}. Unlike full recomputation, which executes every operation for all tokens in \(T\), \(R\) executes the operations that write states for all tokens in \(T\), whereas the operations that only produce layer outputs, including query projections, output gates, attention outputs, and feed-forward networks, are executed only for the selected tokens \(\Omega = \bigcup_j \Omega_j\). However, standard implementations fuse the projections of queries, keys, values, and output gates into a single matrix multiplication, and compute the GDN outputs together with the state update, so that these operations would still be executed for all tokens. We therefore split the fused projections and decouple the GDN output computation from the state update. The outputs of the selected tokens then determine the projection-based steering of the unselected tokens through Equations~\ref{eq:shift} and~\ref{eq:recontext}, and the hidden states of all tokens form the input to the next layer. Since the steering vectors at each layer depend on the outputs of the selected tokens at that layer, the replay proceeds layer by layer.

\begin{algorithm}[!htb]
\caption{Sparse replay of \(T\) on top of \(s(P_n)\) in the reuse method \(R\).}
\label{alg:sparse_replay}
\begin{algorithmic}[1]
\Require Token embeddings \(\hat{h}_t^0\) of \(t \in T\); historical cache \(c_T\); prefix state \(s(P_n)\); prefix directions \(\mu_n^\ell\)
\Ensure Approximate target state \(\hat{s} \approx s(P_n \Vert T)\)
\For{\(\ell = 1, \dots, L-1\)}
  \State Write the states of layer \(\ell\) from \(\hat{h}_t^{\ell-1}\) for all \(t \in T\) \Comment{all tokens}
  \State Compute the outputs \(\hat{h}_t^\ell\) for \(t \in \Omega\) \Comment{selected tokens only}
  \For{each chunk \(T_j\)}
    \State \(\delta_j^\ell \gets \frac{1}{|\Omega_j|}\sum_{t \in \Omega_j}\big(\hat{h}_t^\ell - \tilde{h}_t^\ell\big)\)
    \State \(\hat{h}_t^\ell \gets \tilde{h}_t^\ell + \Pi_{\mu_n^\ell}\big(\delta_j^\ell\big)\) for \(t \in T_j \setminus \Omega_j\)
  \EndFor
\EndFor
\State Write the states of layer \(L\) from \(\hat{h}_t^{L-1}\) for all \(t \in T\)
\State \Return \(\hat{s}\)
\end{algorithmic}
\end{algorithm}

In full attention layers, the keys and values of all tokens are computed at their new positions and written into the KV caches, whereas the queries and output gates are computed only for the selected tokens.

In linear attention layers, the state update requires the keys, values, and gating terms of all tokens, whereas the queries and output gates are only needed to produce outputs. Since the queries pass through a short causal convolution, we compute them only for the tokens within the convolution windows of the selected tokens, as well as the last few tokens of \(T\) that form the convolution state. The chunk-wise scan of GDN~\citep{yang2025gated} processes \(T\) in fixed-size GDN chunks (may different from \(T_j\)) and yields the initial state \(S_{\mathcal{C}}\) of each GDN chunk \(\mathcal{C}\) as part of the state update. Given these states, the output of a selected token \(t \in \mathcal{C}\) is
\begin{equation}
  o_t = \gamma_t\, S_{\mathcal{C}}^{\top} q_t + \sum_{s \in \mathcal{C},\, s \le t} \frac{\gamma_t}{\gamma_s}\,\big(k_s^{\top} q_t\big)\, \tilde{v}_s ,
  \label{eq:gdn_output}
\end{equation}
where \(\gamma_t\) is the product of the decay factors from the start of \(\mathcal{C}\) to \(t\), \(\tilde{v}_s\) denotes the value of token \(s\) after the delta-rule correction, and the scaling factor is omitted for brevity. To this end, we implement the kernels that compute the queries only within the convolution windows of \(\Omega\) and evaluate Equation~\ref{eq:gdn_output} only for \(t \in \Omega\), following the chunk-wise output computation in FlashLinearAttention~\citep{yang2023gated}. As a result, the outputs are computed only for the \(|\Omega|\) selected tokens, while the states are still updated with all tokens in \(T\).

\subsection{GPU Memory}
\label{app:memory}

\paragraph{Cache Layout}
For \(\ell = 1, \dots, L-1\), the historical cache \(c_T\) captured from \(T\) stores only what the reuse method \(R\) requires in Equation~\ref{eq:shift} (the mean hidden state of the selected tokens in each chunk) and Equation~\ref{eq:recontext} (the hidden states of the unselected tokens). The hidden states of the selected tokens are excluded since \(R\) recomputes them. Moreover, \(c_T\) contains no KV caches or GDN states, which are rebuilt by \(R\). The footprint of \(c_T\) is thus dominated by the hidden states of the unselected tokens, which we further quantize to INT8~\citep{dettmers2022gpt3}, roughly halving the footprint relative to BFloat16.

\paragraph{Prefix Statistics}
Maintaining the prefix statistics discussed in Appendix~\ref{app:efficiency} should not break Automatic Prefix Caching (APC) in vLLM. Since hybrid models resume from the prefix cache only at positions where the GDN states are checkpointed, a request that hits the prefix cache skips its cached tokens, and its prefix statistics must be restored at the same position. However, keeping a copy of the statistics for every checkpointed GDN state in GPU memory would compete with the KV caches and \(\mathcal{T}_{\mathrm{cache}}\), since the number of checkpoints grows with the prefix cache. Therefore, we keep only the prefix statistics of running requests in GPU memory and offload the checkpoints to host memory. At the end of each step, the prefix statistics of each request are asynchronously copied to host memory alongside its latest GDN checkpoint, and a request that hits the prefix cache restores the statistics checkpointed at the same position as its cached states. As a result, the GPU memory occupied by the prefix statistics remains constant per request regardless of the size of the prefix cache.

% ===== Theoretical Analysis =====
\section{Theoretical Analysis of Projection Steering}
\label{app:theory}

In this section, we provide a theoretical analysis of the two core design choices of \mymethod: representing each prefix by its mean hidden state and adapting cached tool responses via rank-\(1\) projection. Throughout the analysis, we fix a layer \(\ell \in \{1, \dots, L-1\}\) and omit the superscript \(\ell\) for readability. For any nonzero prefix mean \(\mu = \mu(P) = \frac{1}{|P|}\sum_{t \in P} h_t\), we identify the projection operator \(\Pi_{\mu}\) in Equation~\ref{eq:projection} with the rank-\(1\) orthogonal projection matrix \(\Pi_{\mu} = \frac{\mu \mu^{\top}}{\|\mu\|_2^2}\), so that \(\Pi_{\mu}(x) = \Pi_{\mu} x\), and denote its orthogonal complement by \(\Pi_{\mu}^{\perp} = I - \Pi_{\mu}\), where \(\Pi_{\mu}^{\perp}(x) = x - \Pi_{\mu}(x)\).

\subsection{Why Mean Hidden States}
\label{app:theory-mean}

\begin{proposition}[Optimality of the Prefix Mean]
\label{prop:prefix-mean}
For any prefix \(P\) with nonzero mean hidden state \(\mu(P) = \frac{1}{|P|}\sum_{t \in P} h_t\), (i)~\(\mu(P)\) is the unique single-vector minimizer of the uniform mean squared distance \(\frac{1}{|P|}\sum_{t \in P} \|h_t - z\|_2^2\) over \(z \in \mathbb{R}^d\), and (ii)~the normalized prefix mean \(\mu(P) / \|\mu(P)\|_2\) is the unique maximizer of the average signed alignment \(\frac{1}{|P|}\sum_{t \in P} \xi^{\top} h_t\) over all unit vectors \(\xi \in \mathbb{R}^d\) (\(\|\xi\|_2 = 1\)).
\end{proposition}
\begin{proof}
Expanding the mean squared distance around \(\mu(P)\) yields
\begin{equation}
  \begin{aligned}
    \frac{1}{|P|}\sum_{t \in P} \|h_t - z\|_2^2
    &= \frac{1}{|P|}\sum_{t \in P} \|h_t - \mu(P)\|_2^2 \\
    &\quad + \|z - \mu(P)\|_2^2,
  \end{aligned}
  \label{eq:prefix-mean-mse}
\end{equation}
since \(\sum_{t \in P} (h_t - \mu(P)) = 0\). Because \(\|z - \mu(P)\|_2^2 \ge 0\) with equality if and only if \(z = \mu(P)\), \(\mu(P)\) is the unique least-squares single-vector summary of \(P\). Moreover, for any unit vector \(\xi \in \mathbb{R}^d\) (\(\|\xi\|_2 = 1\)), the Cauchy--Schwarz inequality gives
\begin{equation}
  \frac{1}{|P|}\sum_{t \in P} \xi^{\top} h_t
  = \xi^{\top} \mu(P)
  \le \|\mu(P)\|_2,
  \label{eq:prefix-mean-align}
\end{equation}
with equality achieved uniquely at \(\xi = \mu(P) / \|\mu(P)\|_2\).
\end{proof}

Thus, the normalized prefix mean \(\mu(P) / \|\mu(P)\|_2\) captures a shared directional offset across \(P\). In contrast, maximizing the average squared alignment \(\frac{1}{|P|}\sum_{t \in P} (\xi^{\top} h_t)^2\) yields the top right singular vector of the prefix hidden-state matrix, which captures an unsigned principal axis and requires spectral decomposition, whereas \mymethod maintains \(O(d)\) running sums online (Section~\ref{sec:system} and Appendix~\ref{app:efficiency}).

\paragraph{Attention Mass.}
Uniform averaging also connects naturally to how full attention layers propagate prefix influence and motivates the attention mass gating in Equation~\ref{eq:decontext}. In Algorithm~\ref{alg:attention_mass}, for any full attention head \(i\) at layer \(\ell\), let \(m_{t,i} \in [0, 1]\) denote the total attention mass that token \(t \in T\) places on \(P_o\). Whenever \(m_{t,i} > 0\), let \(\rho_s \ge 0\) (\(\sum_{s \in P_o} \rho_s = 1\)) be the normalized attention weights over \(P_o\), let \(v_s\) be the value vector of prefix token \(s\), and let \(\bar{v}_{P_o} = \frac{1}{|P_o|}\sum_{s \in P_o} v_s\). Since \(\sum_{s \in P_o}(\rho_s - 1/|P_o|) = 0\), the prefix contribution to head \(i\)'s attention output decomposes as
\begin{equation}
  \begin{aligned}
    m_{t,i}\, o_{t,i}^{P_o}
    &= m_{t,i}\, \bar{v}_{P_o} \\
    &\quad + m_{t,i} \sum_{s \in P_o} \left(\rho_s - \frac{1}{|P_o|}\right)(v_s - \bar{v}_{P_o}).
  \end{aligned}
  \label{eq:attn-decomp}
\end{equation}
Applying the triangle and Cauchy--Schwarz inequalities bounds the residual norm by
\begin{equation}
  \begin{aligned}
    &\left\| m_{t,i} \sum_{s \in P_o} \left(\rho_s - \frac{1}{|P_o|}\right)(v_s - \bar{v}_{P_o}) \right\|_2 \\
    &\le m_{t,i} \sqrt{\chi^2(\rho \,\|\, \mathrm{Unif})} \sqrt{\frac{1}{|P_o|}\sum_{s \in P_o} \|v_s - \bar{v}_{P_o}\|_2^2},
  \end{aligned}
  \label{eq:attn-residual}
\end{equation}
where \(\chi^2(\rho \,\|\, \mathrm{Unif}) = |P_o|\sum_{s \in P_o}(\rho_s - 1/|P_o|)^2\). Equation~\ref{eq:attn-decomp} directly supports both mechanisms in Equation~\ref{eq:decontext}. The total attention mass \(m_{t,i}\) scales the entire prefix contribution (motivating token-wise gating by the head-averaged mass \(a_t\)), while the uniform mean term \(m_{t,i}\bar{v}_{P_o}\) forms the leading component whenever within-prefix attention is relatively diffuse or value dispersion is small, with Equation~\ref{eq:attn-residual} bounding the remaining token-specific residual.

\paragraph{Empirical Verification on SWE-Bench Pro.}
To complement this analysis, we empirically compare alternative prefix-direction choices on SWE-Bench Pro. Following the hidden-state deviation evaluation in Appendix~\ref{app:exp-chunk}, we measure hidden-state deviation reduction on unselected tool-response tokens relative to full recomputation under \(P_n\), comparing the full prefix mean against the final prefix token and the top SVD direction computed from sampled prefix states. As shown in Table~\ref{tab:prefix-direction}, steering along the full prefix mean achieves a 5.04\% deviation reduction, outperforming both the final prefix token (4.49\%) and the top SVD direction (4.95\%). These results indicate that the full prefix mean captures the shared prefix direction more effectively than either a single boundary token or a principal singular direction, while avoiding the computational overhead of SVD through \(O(d)\) online running sums.

\begin{table}[!htb]
  \centering
  \resizebox{\linewidth}{!}{%
    \begin{tabular}{lc}
      \toprule
      Prefix Direction & Deviation Reduction (\(\uparrow\)) \\
      \midrule
      Final prefix token & 4.49\% \\
      Top SVD direction & 4.95\% \\
      Full prefix mean (\mymethod) & \textbf{5.04\%} \\
      \bottomrule
    \end{tabular}%
  }
  \caption{Comparison of prefix-direction choices on SWE-Bench Pro, measured by hidden state deviation reduction (higher is better) on unselected tool response tokens relative to full recomputation under \(P_n\).}
  \label{tab:prefix-direction}
\end{table}

\subsection{Why Projection}
\label{app:theory-projection}

\begin{proposition}[Least-Squares Optimality of Projection]
\label{prop:proj-ls}
Given a nonzero prefix direction \(\mu \in \mathbb{R}^d\) and any non-empty set of vectors \(\{x_t\}_{t \in \mathcal{I}} \subset \mathbb{R}^d\) with mean \(\bar{x} = \frac{1}{|\mathcal{I}|}\sum_{t \in \mathcal{I}} x_t\), the unique least-squares fit of the form \(\theta \mu\) (\(\theta \in \mathbb{R}\)) to \(\{x_t\}_{t \in \mathcal{I}}\) is given by \(\hat{\theta}\mu = \Pi_{\mu}(\bar{x})\), where \(\hat{\theta} = \frac{\mu^{\top}\bar{x}}{\|\mu\|_2^2}\).
\end{proposition}
\begin{proof}
Expanding the mean squared error around \(\bar{x}\) yields
\begin{equation}
  \begin{aligned}
    &\frac{1}{|\mathcal{I}|}\sum_{t \in \mathcal{I}} \|x_t - \theta \mu\|_2^2 \\
    &\quad = \frac{1}{|\mathcal{I}|}\sum_{t \in \mathcal{I}} \|x_t - \bar{x}\|_2^2 + \|\bar{x} - \theta \mu\|_2^2,
  \end{aligned}
  \label{eq:proj-ls-obj}
\end{equation}
since \(\sum_{t \in \mathcal{I}} (x_t - \bar{x}) = 0\). The first term is independent of \(\theta\), while the second term is a strictly convex quadratic function of \(\theta\) since \(\mu \neq 0\). Setting its derivative
\[
  \frac{\partial}{\partial \theta} \|\bar{x} - \theta \mu\|_2^2
  = 2\theta \|\mu\|_2^2 - 2\mu^{\top} \bar{x}
\]
to zero gives the unique minimizer
\begin{equation}
  \hat{\theta} = \frac{\mu^{\top} \bar{x}}{\|\mu\|_2^2}, \qquad \hat{\theta}\mu = \Pi_{\mu}(\bar{x}).
  \label{eq:proj-ls-sol}
\end{equation}
\end{proof}

In contrast, minimizing the same squared loss over an unrestricted vector \(y \in \mathbb{R}^d\) yields the unprojected mean \(y = \bar{x}\). Thus, projecting onto \(\mu\) compresses \(d\)-dimensional estimation into a single scalar along the prefix axis, unifying both stages of \mymethod as special cases of Proposition~\ref{prop:proj-ls}.

\paragraph{Decontextualization.}
Instantiating Proposition~\ref{prop:proj-ls} with \(\mathcal{I} = T\), \(x_t = h_t\), and \(\mu = \mu_o\) shows that \(\Pi_{\mu_o}(\bar{h}_T)\) is the least-squares shared component of tool response representations along the original prefix direction \(\mu_o\). Equation~\ref{eq:decontext} then removes a gated fraction of this component from each token via \(\tilde{h}_t = h_t - \lambda a_t \Pi_{\mu_o}(\bar{h}_T)\). This rank-\(1\) update satisfies two exact properties:

\textbf{(1) Orthogonal subspace preservation.} Because \(\Pi_{\mu_o}^{\perp} \Pi_{\mu_o} = 0\), every token \(t \in T\) satisfies
\begin{equation}
  \Pi_{\mu_o}^{\perp}(\tilde{h}_t) = \Pi_{\mu_o}^{\perp}(h_t).
  \label{eq:decontext-orth}
\end{equation}
Consequently, any linear readout \(\phi \in \mathbb{R}^d\) changes by \(\phi^{\top}(\tilde{h}_t - h_t) = -\lambda a_t \phi^{\top} \Pi_{\mu_o}(\bar{h}_T) = -\lambda a_t \frac{(\phi^{\top} \mu_o)(\mu_o^{\top} \bar{h}_T)}{\|\mu_o\|_2^2}\), which vanishes whenever \(\phi \perp \mu_o\) and otherwise scales with \(a_t\) and the readout's alignment with \(\mu_o\).

\textbf{(2) Controlled mean-axis attenuation.} Averaging Equation~\ref{eq:decontext} over \(t \in T\) and applying \(\Pi_{\mu_o}\) (using \(\Pi_{\mu_o}^2 = \Pi_{\mu_o}\)) gives
\begin{equation}
  \Pi_{\mu_o}(\bar{\tilde{h}}_T) = (1 - \lambda \bar{a}_T)\,\Pi_{\mu_o}(\bar{h}_T),
  \label{eq:decontext-atten}
\end{equation}
where \(\bar{\tilde{h}}_T = \frac{1}{|T|}\sum_{t \in T}\tilde{h}_t\) and \(\bar{a}_T = \frac{1}{|T|}\sum_{t \in T} a_t \in [0, 1]\). Hence, at least a fraction \(1 - \lambda\) of the mean component along \(\mu_o\) is retained (e.g., at least 90\% under our default setting \(\lambda = 0.1\)).

Together, Equations~\ref{eq:decontext-orth} and~\ref{eq:decontext-atten} explain why conservative gated attenuation is effective in practice. Because \mymethod derives \(\mu_o\) directly from the unlabeled prefix \(P_o\) instead of contrastive pairs~\citep{rimsky2024steering}, components in \(\mu_o^{\perp}\) are preserved exactly, while obsolete prefix interference and any task-relevant conditioning aligned with \(\mu_o\) are scaled along the same axis. Retaining most of the mean projection therefore suppresses prefix interference without removing useful task conditioning, consistent with our finding in Section~\ref{sec:motivation-motivation} that completely removing prefix influence (i.e., oracle decontextualization) worsens output KL divergence.

\paragraph{Recontextualization.}
Instantiating Proposition~\ref{prop:proj-ls} for each chunk \(T_j\) with \(\mathcal{I} = \Omega_j\), \(x_t = \hat{h}_t - \tilde{h}_t\), and \(\mu = \mu_n\) yields the shared steering vector \(\Pi_{\mu_n}(\delta_j)\) in Equation~\ref{eq:recontext}. Compared with applying the full \(d\)-dimensional shift \(\delta_j\) directly, projecting onto \(\mu_n\) reduces per-chunk estimation from \(d\) degrees of freedom to a single scalar, filtering out token-specific variations in the \((d - 1)\)-dimensional orthogonal subspace \(\mu_n^{\perp}\) when \(\delta_j\) is estimated from only a few leading tokens. Furthermore, adding this shared rank-\(1\) vector to all unselected tokens \(t \in T_j \setminus \Omega_j\) preserves both their orthogonal components \(\Pi_{\mu_n}^{\perp}(\hat{h}_t) = \Pi_{\mu_n}^{\perp}(\tilde{h}_t)\) and their within-chunk pairwise differences \(\hat{h}_t - \hat{h}_{t'} = \tilde{h}_t - \tilde{h}_{t'}\) for \(t, t' \in T_j \setminus \Omega_j\).

To characterize how projection improves the representations of unselected tokens over no steering, let \(h_t^{\star}\) denote the full-recomputation hidden state of \(t \in T_j \setminus \Omega_j\) under \(P_n \Vert T\), let \(\delta_t^{\star} = h_t^{\star} - \tilde{h}_t\) be the target correction, and let \(\bar{\delta}_j^{\star} = \frac{1}{|T_j \setminus \Omega_j|}\sum_{t \in T_j \setminus \Omega_j} \delta_t^{\star}\). For any shared steering vector \(y \in \mathbb{R}^d\) applied to \(T_j \setminus \Omega_j\), the mean squared error decomposes as
\begin{equation}
  \begin{aligned}
    \mathcal{L}_j(y)
    &= \frac{1}{|T_j \setminus \Omega_j|}\sum_{t \in T_j \setminus \Omega_j} \|\delta_t^{\star} - y\|_2^2 \\
    &= \mathcal{L}_j(\bar{\delta}_j^{\star}) + \|\bar{\delta}_j^{\star} - y\|_2^2.
  \end{aligned}
  \label{eq:recontext-mse}
\end{equation}
Using the orthogonal decomposition \(\|x\|_2^2 = \|\Pi_{\mu_n}(x)\|_2^2 + \|\Pi_{\mu_n}^{\perp}(x)\|_2^2\) for \(y = \Pi_{\mu_n}(\delta_j)\) yields
\begin{equation}
  \begin{aligned}
    &\mathcal{L}_j(0) - \mathcal{L}_j\big(\Pi_{\mu_n}(\delta_j)\big) \\
    &\quad = \|\Pi_{\mu_n}(\bar{\delta}_j^{\star})\|_2^2 - \|\Pi_{\mu_n}(\delta_j - \bar{\delta}_j^{\star})\|_2^2.
  \end{aligned}
  \label{eq:recontext-gain}
\end{equation}

\begin{figure*}[!htb]
    \centering
    \begin{subfigure}[b]{0.49\linewidth}
        \centering
        \includegraphics[width=\linewidth]{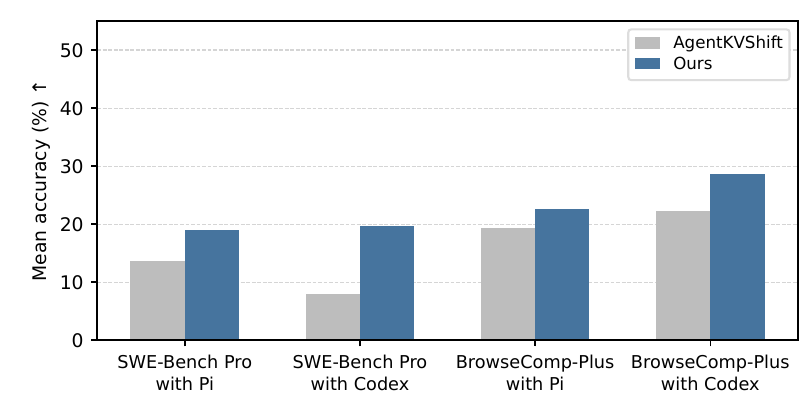}
        \caption{}
    \end{subfigure}
    \hfill
    \begin{subfigure}[b]{0.49\linewidth}
        \centering
        \includegraphics[width=\linewidth]{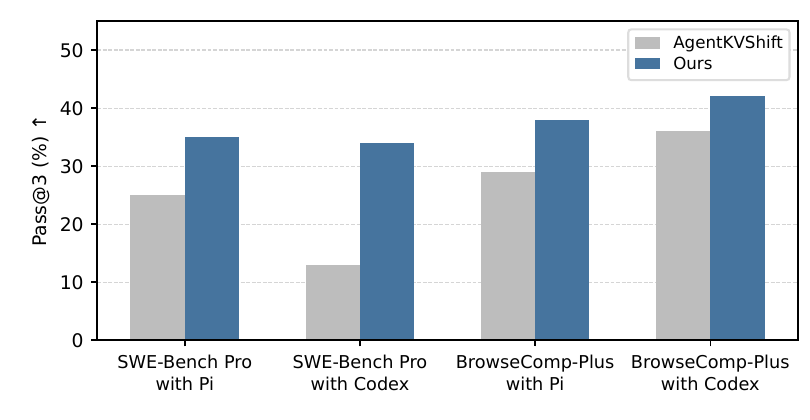}
        \caption{}
    \end{subfigure}

    \begin{subfigure}[b]{0.49\linewidth}
        \centering
        \includegraphics[width=\linewidth]{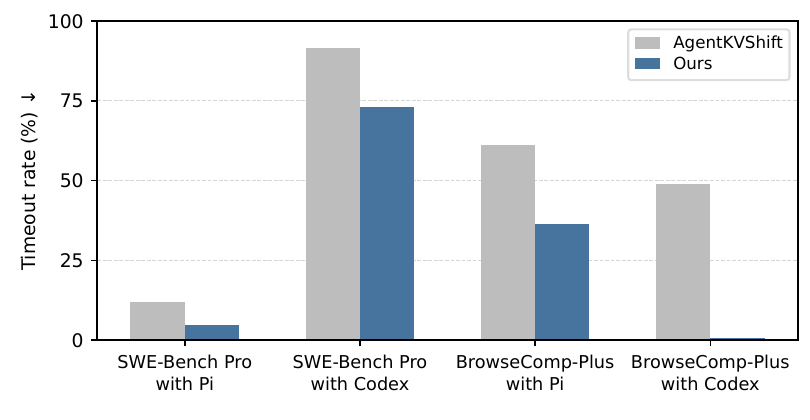}
        \caption{}
    \end{subfigure}
    \hfill
    \begin{subfigure}[b]{0.49\linewidth}
        \centering
        \includegraphics[width=\linewidth]{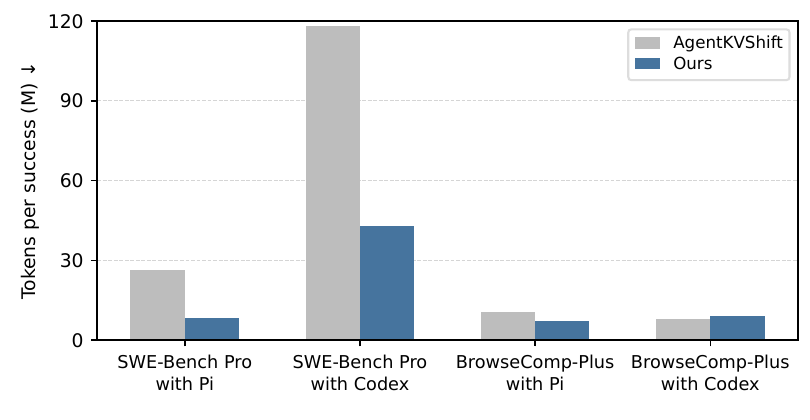}
        \caption{}
    \end{subfigure}

    \caption{Comparison of \mymethod and AgentKVShift with Qwen3.5-9B.}
    \label{fig:exp-agentkvshift}
\end{figure*}

Equation~\ref{eq:recontext-gain} decomposes the improvement over no steering (\(y = 0\)) into the recoverable target shift along \(\mu_n\) minus the estimation and extrapolation error from \(\Omega_j\) to \(T_j \setminus \Omega_j\) along \(\mu_n\). This directly explains the chunk-size trade-off observed in Appendix~\ref{app:exp-chunk}. Small chunks (\(w = 64\)) incur larger estimation error \(\|\Pi_{\mu_n}(\delta_j - \bar{\delta}_j^{\star})\|_2^2\) due to fitting from only a few leading tokens, whereas overly large chunks (\(w = 4096\)) extrapolate from unrepresentative leading tokens to the point that \(\|\Pi_{\mu_n}(\delta_j - \bar{\delta}_j^{\star})\|_2^2 > \|\Pi_{\mu_n}(\bar{\delta}_j^{\star})\|_2^2\), resulting in the negative deviation reduction in Figure~\ref{fig:exp-chunk-large}(b).

Consistent with this layer-level hidden-state analysis, projection steering empirically reduces full-vocabulary output KL divergence as well as deviations in both KV caches and recurrent states, while improving end-to-end agent performance.

% ===== More results =====
\section{Additional Results}
\label{app:more-results}

\subsection{Additional Results with Qwen3.8-27B}
\label{app:scale}

Additional results on BrowseComp-Plus with Qwen3.8-27B are shown in Table~\ref{tab:exp-scaling-bcp}.

\begin{table}[!htb]
  \centering
  \resizebox{\linewidth}{!}{%
    \begin{tabular}{lcccc}
      \toprule
      Methods
        & \makecell{Mean \\ Accuracy (\(\uparrow\))}
        & \makecell{Pass@3 \\ (\(\uparrow\))}
        & \makecell{Timeout \\ Rate (\(\downarrow\))}
        & \makecell{Tokens per \\ Success (\(\downarrow\))} \\
      \midrule
      \makecell[l]{No Reuse\\[2pt]\quad (upper bound)}
        & 35.67 & 55 & 20.67 & 825.60K \\
      \makecell[l]{Naive Reuse\\[2pt]\quad (lower bound)}
        & 34.67 & 49 & 27.00 & 845.03K \\
      \midrule
      \makecell[l]{LinearKV\\[2pt]\quad (w/ CacheBlend)}
        & 32.33 & 47 & \underline{40.00} & \textbf{689.44K} \\
      \makecell[l]{LinearKV\\[2pt]\quad (w/ EPIC)}
        & \underline{36.00} & \underline{53}
        & \textbf{22.67} & 834.23K \\
      \makecell[l]{LinearKV\\[2pt]\quad (w/ ProphetKV)}
        & 33.67 & 46 & 40.33 & \underline{690.23K} \\
      \midrule
      \mymethod
        & \textbf{38.33} & \textbf{57}
        & \textbf{22.67} & 752.45K \\
      \bottomrule
    \end{tabular}%
  }
  \caption{Performance on BrowseComp-Plus with Qwen3.8-27B evaluated in Pi under a recomputation ratio of 20\% (\(r=0.2\)). For \mymethod, we use a chunk size of \(w=256\).}
  \label{tab:exp-scaling-bcp}
\end{table}

\subsection{Additional Comparison with AgentKVShift}
\label{app:exp-agentkvshift}

While we evaluate \mymethod against various baselines in Tables~\ref{tab:exp-main-swe} and \ref{tab:exp-main-bcp}, we do not include AgentKVShift~\cite{pandey2026agentkvshift} as a direct baseline because it only updates the KV cache and cannot be applied to hybrid models or serve as a LinearKV selector. In contrast, \mymethod updates hidden states via steering vectors, enabling it to support different architectures. Nevertheless, we compare both methods in Figure~\ref{fig:exp-agentkvshift}. For Qwen3.5-9B, the AgentKVShift baseline corrects only the KV caches of full attention layers while retaining the new prefix's state in linear attention layers.

\begin{figure*}[!htb]
    \begin{subfigure}[b]{0.49\linewidth}
        \centering
        \includegraphics[width=\linewidth]{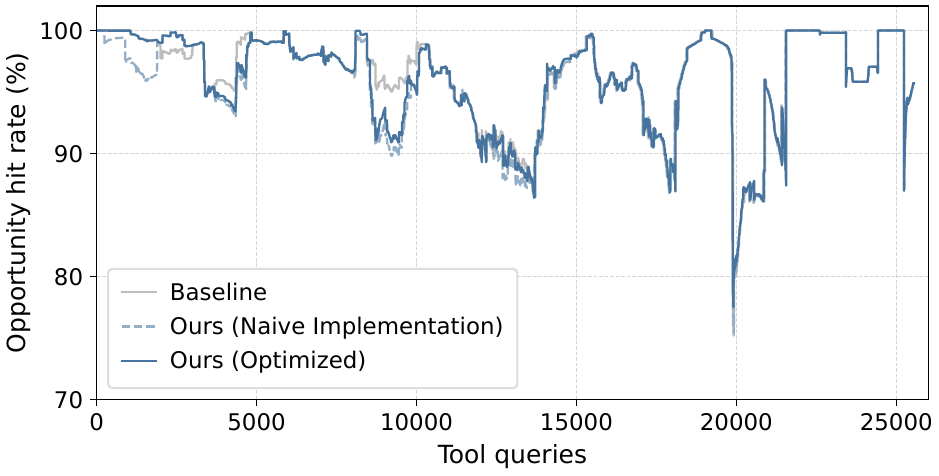}
        \caption{}
    \end{subfigure}
    \hspace{0.01\linewidth}
    \begin{subfigure}[b]{0.49\linewidth}
        \centering
        \includegraphics[width=\linewidth]{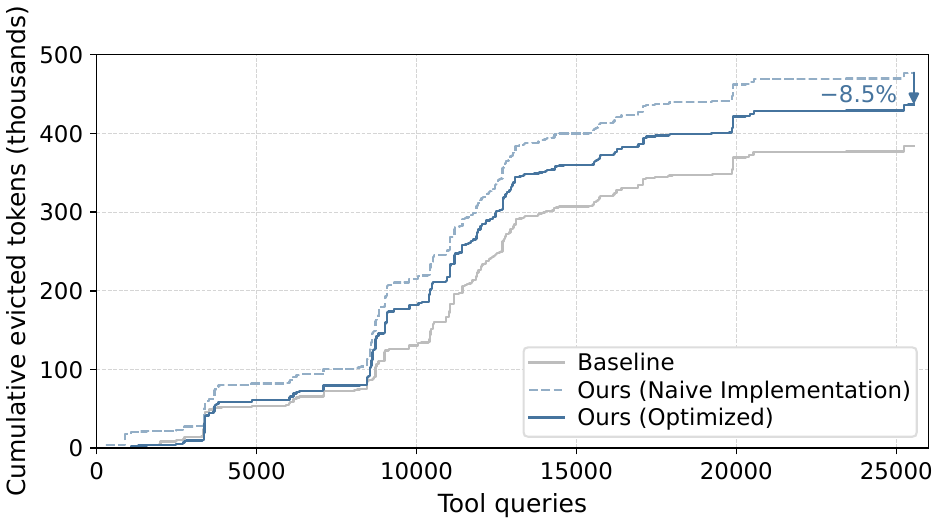}
        \caption{}
    \end{subfigure}

    \caption{GPU memory management under an 8 GB memory budget. \textbf{(a)} Opportunity hit rate over the most recent 1,000 tool queries. \textbf{(b)} Cumulative eviction-miss tokens. Results under a 4 GB budget are shown in Figure~\ref{fig:memory-4g}.}
    \label{fig:memory-8g}
\end{figure*}

\begin{figure*}[!htb]
    \begin{subfigure}[b]{0.49\linewidth}
        \centering
        \includegraphics[width=\linewidth]{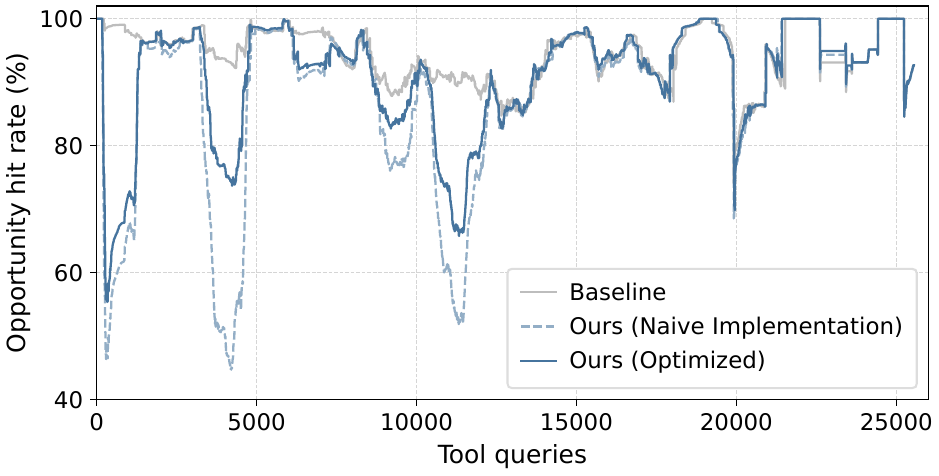}
        \caption{}
    \end{subfigure}
    \hspace{0.01\linewidth}
    \begin{subfigure}[b]{0.49\linewidth}
        \centering
        \includegraphics[width=\linewidth]{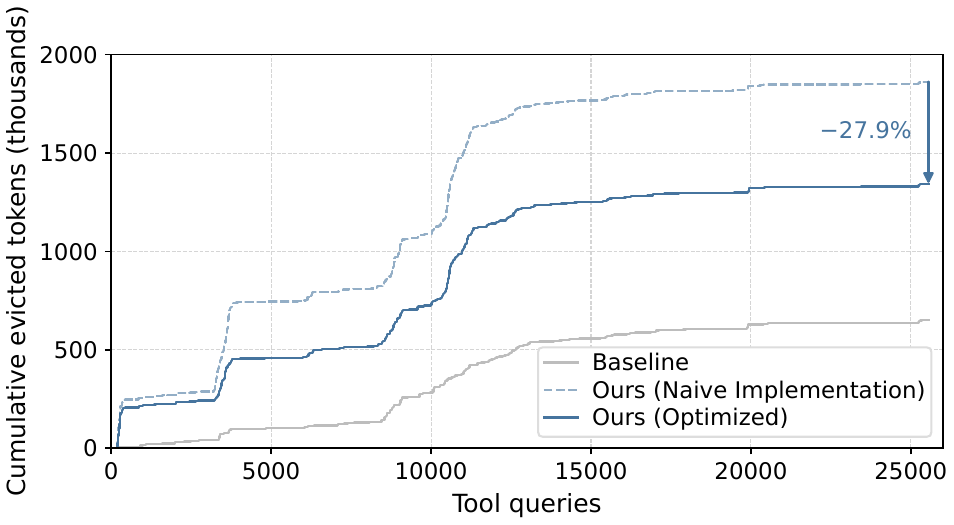}
        \caption{}
    \end{subfigure}

    \caption{GPU memory management under an 4 GB memory budget. \textbf{(a)} Opportunity hit rate over the most recent 1,000 tool queries. \textbf{(b)} Cumulative eviction-miss tokens.}
    \label{fig:memory-4g}
\end{figure*}

Compared to AgentKVShift, \mymethod consistently improves Pass@3 by 6\%-21\% across SWE-Bench Pro and BrowseComp-Plus. Although AgentKVShift reduces timeouts relative to LinearKV, \mymethod achieves higher mean accuracy and lower timeout rates than AgentKVShift in all settings, as its projection-based steering adapts both KV caches and recurrent states. Additionally, \mymethod uses fewer tokens per success in three of the four settings, further highlighting its overall advantage in both accuracy and efficiency.

\subsection{Additional Results on End-to-End Efficiency Evaluation}
\label{app:more-end-to-end}

\begin{table}[!htb]
  \centering
  \resizebox{\linewidth}{!}{%
    \begin{tabular}{lcccc}
      \toprule
      \multirow{2}{*}{Methods}
        & \multicolumn{2}{c}{SWE-Bench Pro}
        & \multicolumn{2}{c}{BrowseComp-Plus} \\
      \cmidrule(lr){2-3}\cmidrule(lr){4-5}
        & Pi & Codex & Pi & Codex \\
      \midrule
      \multicolumn{5}{l}{\textit{Latency (min/trial, \(\downarrow\))}} \\
      \addlinespace[2pt]
      LinearKV (w/ CacheBlend)
        & \underline{34.58} & 47.54 & 26.40 & \underline{18.23} \\
      LinearKV (w/ EPIC)
        & 40.55 & \underline{47.29} & 25.01 & 18.73 \\
      LinearKV (w/ ProphetKV)
        & 41.79 & 49.11 & \underline{24.57} & 22.24 \\
      % \midrule
      \mymethod (\(w=256\))
        & \textbf{14.90} & \textbf{43.66}
        & \textbf{21.95} & \textbf{16.25} \\
      \midrule
      \multicolumn{5}{l}{\textit{Throughput (trials/h, \(\uparrow\))}} \\
      \addlinespace[2pt]
      LinearKV (w/ CacheBlend)
        & 4.63 & \underline{4.73} & 6.62 & \underline{11.60} \\
      LinearKV (w/ EPIC)
        & 4.74 & 3.96 & \underline{9.28} & 11.39 \\
      LinearKV (w/ ProphetKV)
        & \underline{4.83} & 3.96 & 8.52 & 9.83 \\
      % \midrule
      \mymethod (\(w=256\))
        & \textbf{10.20} & \textbf{4.84}
        & \textbf{10.50} & \textbf{12.93} \\
      \bottomrule
    \end{tabular}%
  }
  \caption{End-to-end agent efficiency (latency and throughput) on SWE-Bench Pro and BrowseComp-Plus with Qwen3.5-9B. Latency (lower is better) is the mean wall-clock time spent on agent execution per trial. Throughput (higher is better) is the number of trials executed per hour over the total wall-clock duration.}
  \label{tab:exp-end-to-end-efficiency}
\end{table}

In Section~\ref{sec:exp-efficiency}, we adopt replay to isolate inference efficiency from environment noise and prevent baselines from falling into repeated exploration and timeouts. To provide a more comprehensive evaluation, we report the end-to-end efficiency results comparing \mymethod and LinearKV in Table~\ref{tab:exp-end-to-end-efficiency}. The results show that \mymethod consistently reduces latency and improves throughput across all four settings.

\subsection{Additional Results on GPU Memory Optimization}
\label{app:more-memory}

Results on GPU memory management are shown in Figures~\ref{fig:memory-8g} and \ref{fig:memory-4g}.

\begin{figure*}[!htb]
    \centering
    \begin{subfigure}[b]{0.475\linewidth}
        \centering
        \includegraphics[width=\linewidth]{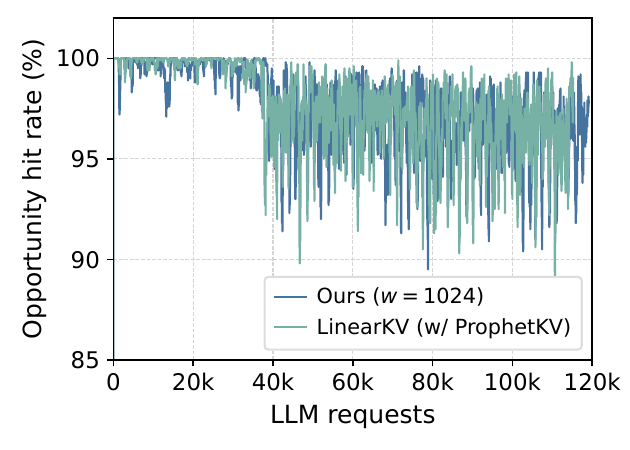}
        \caption{}
    \end{subfigure}
    \hfill
    \begin{subfigure}[b]{0.475\linewidth}
        \centering
        \includegraphics[width=\linewidth]{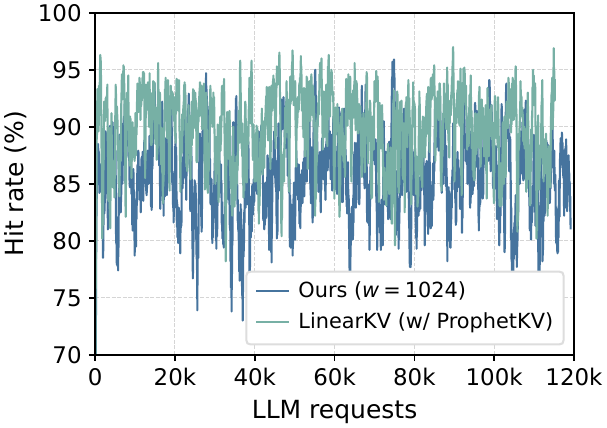}
        \caption{}
    \end{subfigure}

    \begin{subfigure}[b]{0.475\linewidth}
        \centering
        \includegraphics[width=\linewidth]{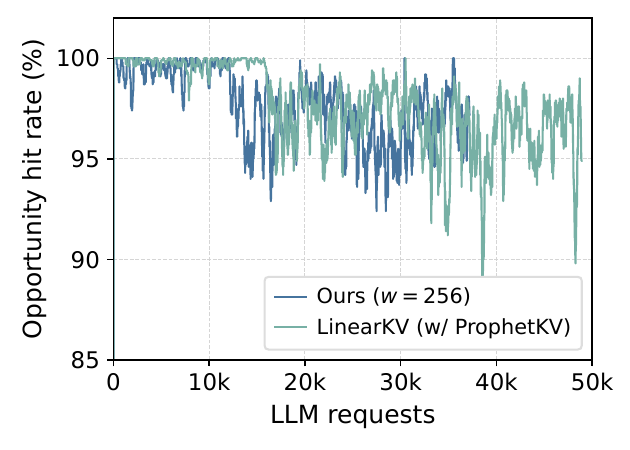}
        \caption{}
    \end{subfigure}
    \hfill
    \begin{subfigure}[b]{0.475\linewidth}
        \centering
        \includegraphics[width=\linewidth]{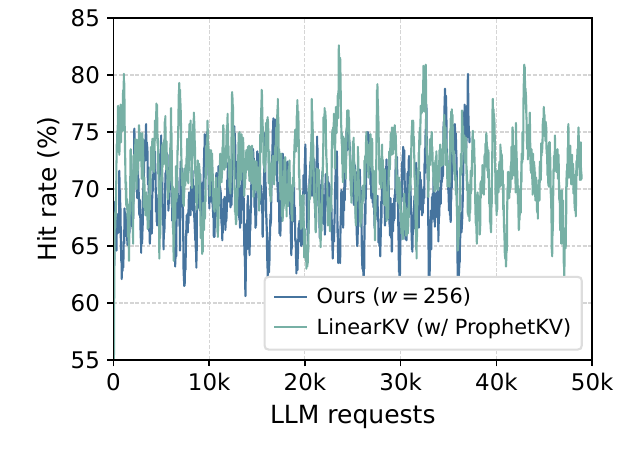}
        \caption{}
    \end{subfigure}

    \caption{Tool-cache hit rates for \mymethod and LinearKV with ProphetKV using Codex.
    \textbf{(a)} Opportunity hit rate on SWE-Bench Pro.
    \textbf{(b)} Hit rate on SWE-Bench Pro.
    \textbf{(c)} Opportunity hit rate on BrowseComp-Plus.
    \textbf{(d)} Hit rate on BrowseComp-Plus.}
    \label{fig:benchmark-hit-rate}
\end{figure*}

We evaluate GPU memory management in Section~\ref{sec:exp-memory} by replaying randomly sampled trajectories. To further examine it under real agent execution, we additionally collect the opportunity hit rate and the (actual tool-cache) hit rate from the vLLM logs of our main experiments on SWE-Bench Pro and BrowseComp-Plus. As shown in Figure~\ref{fig:benchmark-hit-rate}, \mymethod achieves opportunity hit rates and hit rates very close to those of the best-performing baseline, LinearKV with ProphetKV, on both benchmarks. These results are consistent with the replay results, suggesting that the memory optimizations of \mymethod remain effective in real agentic workloads.

\subsection{Effect of Recomputation Ratio}
\label{app:exp-ratio}

We investigate the effect of the recomputation ratio on BrowseComp-Plus with Qwen3.5-9B in Codex, varying it from 0.05 to 0.4. On long-context benchmarks commonly used to evaluate PIC methods (e.g., LongBench~\citep{bai2024longbench} and RULER~\citep{hsieh2024ruler}), a higher recomputation ratio typically leads to better performance. In contrast, each task in BrowseComp-Plus has a 30-minute time budget, where a higher ratio incurs additional computation at each tool reuse and may cause the agent to time out. As shown in Table~\ref{tab:exp-ratio-bcp}, increasing the recomputation ratio of LinearKV from 0.2 to 0.4 consistently degrades its mean accuracy by 2.67\%--3.34\% across all selectors, while the timeout rate rises sharply from 1.33\%--15.33\% to 31.67\%--45.00\%. Conversely, an overly low ratio also leads to frequent timeouts due to insufficient context adaptation (e.g., LinearKV with ProphetKV reaches a timeout rate of 53.33\% at a ratio of 0.05), and the optimal ratio of LinearKV varies across selectors, making it sensitive to this hyperparameter. In contrast, \mymethod with \(w=256\) achieves the highest mean accuracy of 29.00\% among all configurations with a ratio of only 0.1, surpassing the strongest LinearKV configuration (i.e., EPIC with a ratio of 0.2) by 1.67\% while reducing the tokens per success by 59.8\%. Moreover, \mymethod with \(w=1024\) keeps the timeout rate within 23.33\%--29.00\% and the tokens per success within 4.94M--5.85M across all ratios, whereas those of LinearKV fluctuate within 1.33\%--53.33\% and 5.75M--13.23M, respectively. These results suggest that \mymethod effectively adapts reused tool responses to the new context by recomputing only a small subset of tokens, which is particularly desirable for agentic scenarios with a limited time budget.

\begin{table*}[!htb]
  \centering
  \resizebox{0.8\linewidth}{!}{%
    \begin{tabular}{lccccc}
      \toprule
      Methods
        & \makecell{Recomputation\\Ratio}
        & \makecell{Mean\\Accuracy (\(\uparrow\))}
        & \makecell{Pass@3\\(\(\uparrow\))}
        & \makecell{Timeout\\Rate (\(\downarrow\))}
        & \makecell{Tokens per\\Success (\(\downarrow\))} \\
      \midrule

      \multirow[c]{4}{*}{LinearKV (w/ CacheBlend)}
        & 0.05 & 26.00 & 45 & 25.00 & 5.75M  \\
        & 0.1  & 24.33 & 43 & 14.33 & 6.32M  \\
        & 0.2  & 25.00 & 39 & 1.33  & 11.73M \\
        & 0.4  & 22.33 & 33 & 45.00 & 6.11M  \\
      \midrule

      \multirow[c]{4}{*}{LinearKV (w/ EPIC)}
        & 0.05 & 22.00 & 37 & 29.67 & 6.76M  \\
        & 0.1  & 25.33 & 39 & 28.67 & 5.91M  \\
        & 0.2  & 27.33 & 43 & 3.00  & 11.63M \\
        & 0.4  & 24.00 & 42 & 31.67 & 6.14M  \\
      \midrule

      \multirow[c]{4}{*}{LinearKV (w/ ProphetKV)}
        & 0.05 & 17.67 & 32 & 53.33 & 9.51M  \\
        & 0.1  & 21.67 & 36 & 39.00 & 7.29M  \\
        & 0.2  & 25.67 & 41 & 15.33 & 13.23M \\
        & 0.4  & 22.33 & 33 & 45.00 & 6.11M  \\
      \midrule

      \multirow[c]{4}{*}{\mymethod (\(w=256\))}
        & 0.05 & 25.67 & 41 & 24.33 & 5.20M  \\
        & 0.1  & 29.00 & 45 & 26.00 & 4.68M  \\
        & 0.2  & 28.67 & 42 & 0.67  & 8.95M  \\
        & 0.4  & 24.67 & 39 & 25.00 & 5.60M  \\
      \midrule

      \multirow[c]{4}{*}{\mymethod (\(w=1024\))}
        & 0.05 & 27.33 & 40 & 23.33 & 5.35M  \\
        & 0.1  & 26.00 & 46 & 28.67 & 5.12M  \\
        & 0.2  & 27.00 & 40 & 29.00 & 4.94M  \\
        & 0.4  & 23.33 & 38 & 28.67 & 5.85M  \\
      \bottomrule
    \end{tabular}%
  }
  \caption{Performance on BrowseComp-Plus with Qwen3.5-9B evaluated in Codex across different recomputation ratios.}
  \label{tab:exp-ratio-bcp}
\end{table*}

\subsection{Effect of Chunk Size}
\label{app:exp-chunk}

\begin{figure}[!htb]
    \centering
    \begin{subfigure}[b]{\linewidth}
        \centering
        \includegraphics[width=0.87\linewidth]{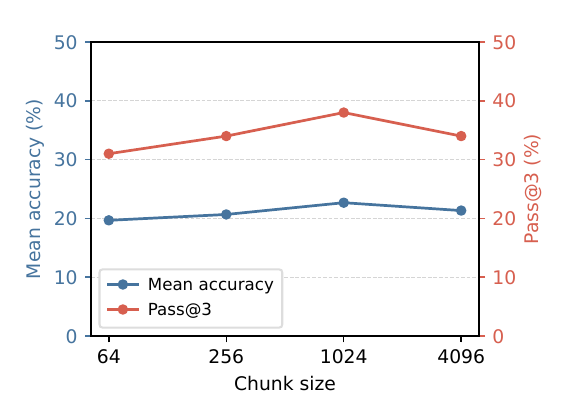}
        \caption{}
    \end{subfigure}
    
    \begin{subfigure}[b]{\linewidth}
        \centering
        \includegraphics[width=0.87\linewidth]{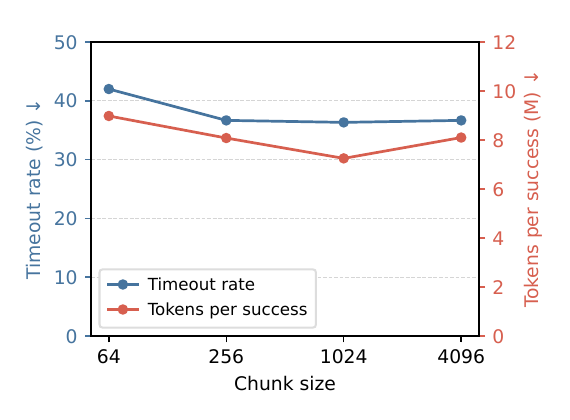}
        \caption{}
    \end{subfigure}
    \caption{Effect of chunk size on BrowseComp-Plus with Qwen3.5-9B evaluated in Pi.}
    \label{fig:exp-chunk}
\end{figure}

We evaluate \mymethod with chunk sizes from 64 to 4,096 on BrowseComp-Plus with Pi in Figure~\ref{fig:exp-chunk}. A chunk size of 1,024 achieves the highest mean accuracy of 22.67\% and Pass@3 of 38\%, while yielding the lowest timeout rate of 36.33\% and requiring the fewest tokens per success at 7.25M. Increasing the chunk size to 4,096 worsens all four metrics, indicating that larger chunks do not necessarily improve performance.

To further analyze the effect of the chunk size \(w\), we examine two illustrative cases of tool-response reuse. For each case, we report the hidden state deviation of the unselected tokens from their fully recomputed counterparts. We also report the deviation reduction, which quantifies the improvement over the cached states before recontextualization. The chunk size involves a trade-off between the granularity of local updates and the reliability of coefficient estimation. Smaller chunks enable finer-grained local updates, yet their steering coefficients are estimated from only a few leading recomputed tokens, whose states can be affected by the approximate cache states of preceding chunks.

\begin{figure}[!htb]
    \centering
    \begin{subfigure}[b]{\linewidth}
        \centering
        \includegraphics[width=0.82\linewidth]{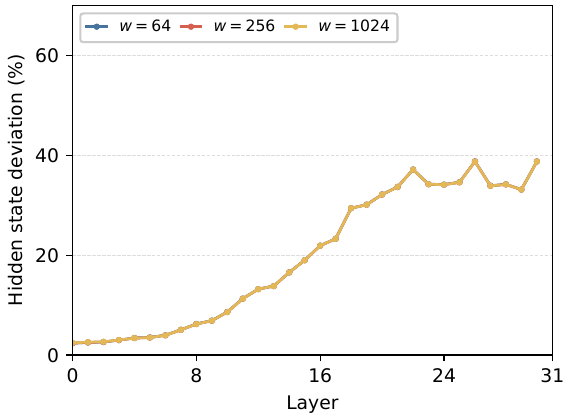}
        \caption{}
    \end{subfigure}
    
    \begin{subfigure}[b]{\linewidth}
        \centering
        \includegraphics[width=0.82\linewidth]{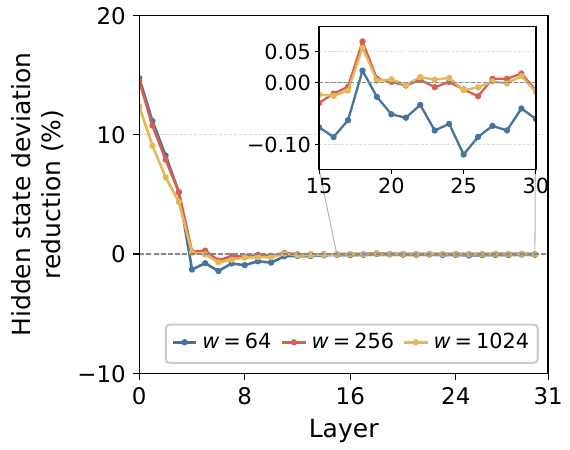}
        \caption{}
    \end{subfigure}
    \caption{\textbf{(a)} Hidden state deviation and \textbf{(b)} deviation reduction under a small chunk size, comparing \(w=64\) with \(w=256\) and \(w=1024\).}
    \label{fig:exp-chunk-small}
\end{figure}

In the first case illustrated in Figure~\ref{fig:exp-chunk-small}, \(w=64\) yields larger deviations than \(w=256\) and \(w=1024\) in later layers, which is consistent with estimation errors limiting the benefits of local fitting. In contrast, larger chunks can suffer when the leading tokens are not representative of the remaining tokens in the chunk.

\begin{figure}[!htb]
    \centering
    \begin{subfigure}[b]{\linewidth}
        \centering
        \includegraphics[width=0.82\linewidth]{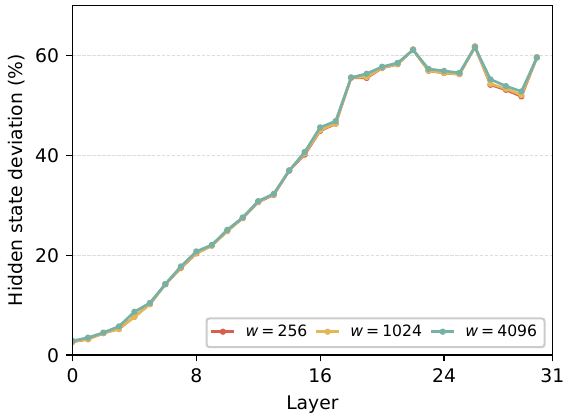}
        \caption{}
    \end{subfigure}
    
    \begin{subfigure}[b]{\linewidth}
        \centering
        \includegraphics[width=0.82\linewidth]{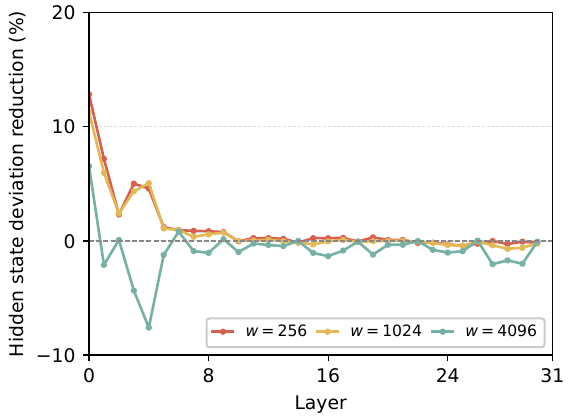}
        \caption{}
    \end{subfigure}
    \caption{\textbf{(a)}Hidden state deviation and \textbf{(b)} deviation reduction under a large chunk size, comparing \(w=4096\) with \(w=256\) and \(w=1024\).}
    \label{fig:exp-chunk-large}
\end{figure}

In the second case shown in Figure~\ref{fig:exp-chunk-large}, \(w=4096\) yields negative deviation reductions in multiple layers, indicating that recontextualization increases the deviation from full recomputation. Further analysis shows that the updates estimated from the leading tokens exceed those required by the remaining tokens. This mismatch persists even when the estimates are obtained from fully recomputed states, which closely match those obtained from replayed states. These results suggest that the leading tokens are insufficiently representative of the rest of the chunk, causing their estimated updates to overcorrect the remaining tokens. Together, these two cases demonstrate that estimation errors can limit the benefits of local fitting in small chunks, whereas insufficiently representative leading tokens can cause the estimated updates to extrapolate poorly to the remaining tokens in large chunks.

\subsection{Effect of Token Selection Strategy}
\label{app:token-select}

We select leading tokens within each chunk for recomputation as a trade-off between performance and efficiency. To evaluate the effect of different token selection strategies, we compare leading-token selection with other simple strategies and an importance-based strategy. Specifically, we use middle, trailing, and random tokens as the simple baselines. Additionally, we adopt the selection strategy from CacheBlend (based on K deviations) as the importance-based baseline.

As shown in Table~\ref{tab:token_selection}, we observe that Leading outperforms Middle, Trailing, and Random on KL. A possible explanation is that its selected tokens have no preceding reused (cached) tokens within the same chunk, which may help them more accurately estimate the steering induced by the new prefix. In contrast, Leading performs slightly worse than the importance-based baseline. However, the importance-based method incurs 2.39x the latency of Leading, and Random likewise exhibits even higher latency while achieving worse performance. In particular, both methods typically scatter the selected tokens across each chunk, whereas Leading recomputes a contiguous block. This splits attention queries into more short runs and reduces overlap between GDN convolution windows, thereby increasing latency.

\begin{table}[t]
    \centering
    \resizebox{\linewidth}{!}{
        \begin{tabular}{lcc}
            \toprule
            Strategies & KL (\(\downarrow\)) & Latency (\(\downarrow\)) \\
            \midrule
            Leading 20\%            & 0.0176 & 1.00\(\times\) \\
            Middle 20\%             & 0.0192 & 1.00\(\times\) \\
            Trailing 20\%           & 0.0187 & 1.00\(\times\) \\
            Random 20\%             & 0.0182 & 3.18\(\times\) \\
            \midrule
            Top 20\% by K deviation & 0.0167 & 2.39\(\times\) \\
            \bottomrule
        \end{tabular}
    }%
    \caption{Comparison of token selection strategies for recomputation. In all strategies, 20\% of the tokens in each chunk are recomputed. KL denotes the full-vocabulary KL divergence from full recomputation under the same new prefix. Latency is relative to the leading-token selection strategy used in \mymethod.}
    \label{tab:token_selection}
\end{table}

% ===== Failure Modes =====
\section{Failure Mode Analysis of PIC Methods}
\label{app:failure}

\begin{figure*}[!htb]
    \centering
    \begin{subfigure}[b]{\linewidth}
        \centering
        \includegraphics[width=0.98\linewidth]{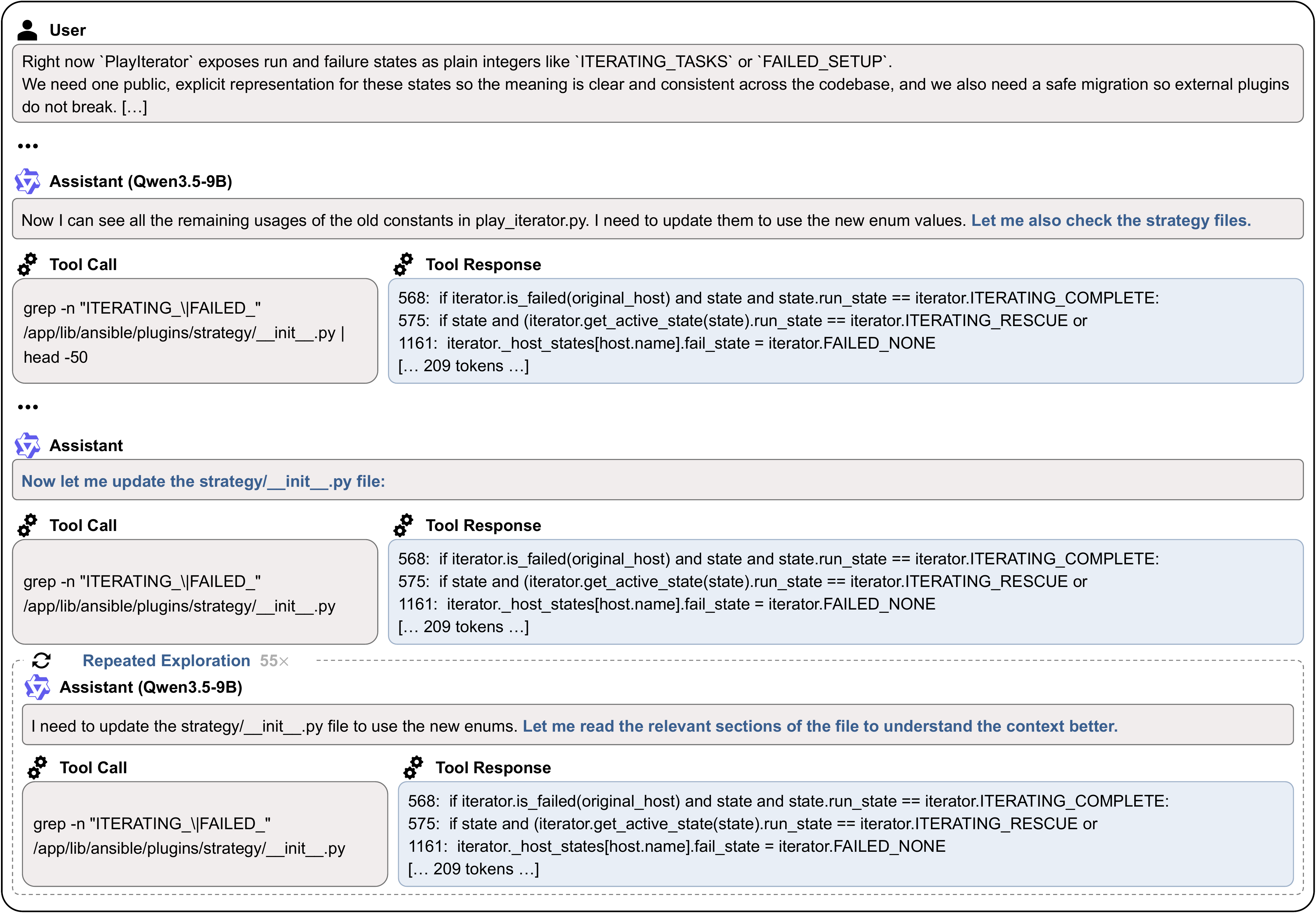}
        \caption{}
        \label{fig:failure_case_1}
    \end{subfigure}
    
    \begin{subfigure}[b]{\linewidth}
        \centering
        \includegraphics[width=0.98\linewidth]{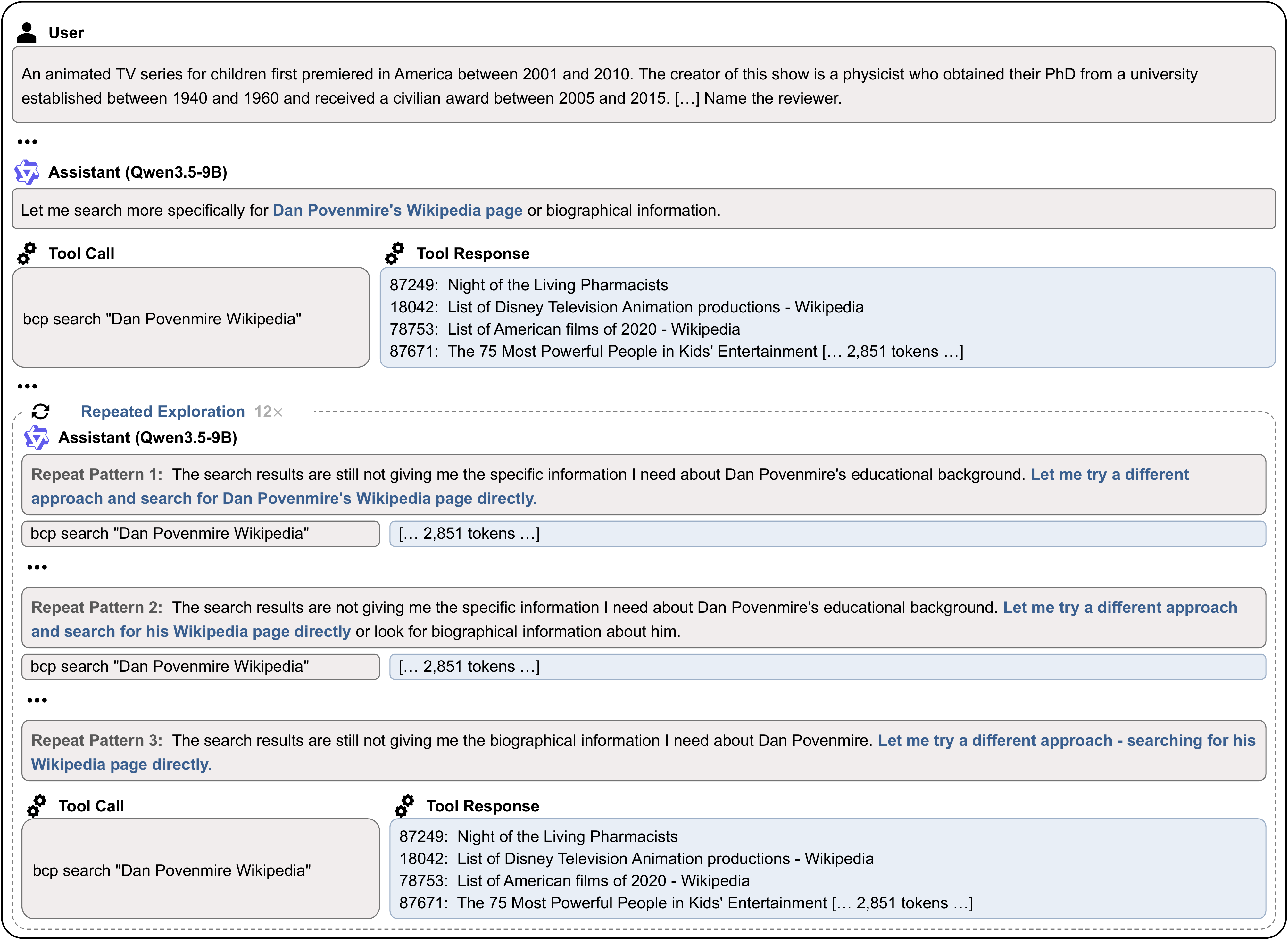}
        \caption{}
        \label{fig:failure_case_2}
    \end{subfigure}
    \caption{Two representative cases of repeated exploration observed on \textbf{(a)} SWE-Bench Pro using LinearKV with EPIC and \textbf{(b)} BrowseComp-Plus using LinearKV with ProphetKV.}
    \label{fig:failure_case}
\end{figure*}

We present two representative cases of repeated exploration, where the model repeatedly issues an exploratory tool call even after receiving a successful and non-empty response, failing to move on to subsequent actions.
In Figure~\ref{fig:failure_case_1}, the agent is asked to replace the integer run and failure states of Ansible's \texttt{PlayIterator} with a public enum type. After locating the remaining usages of the legacy constants in the strategy file via \texttt{grep}, the agent states that it will update the file, yet re-issues the identical \texttt{grep} command 55 consecutive times, receiving the same response each time without making any edit.
In Figure~\ref{fig:failure_case_2}, the agent attempts to verify the educational background of Dan Povenmire. Although it repeatedly acknowledges that the retrieved results lack the required biographical information and claims to ``try a different approach'', it submits the same query (tool call) ``Dan Povenmire Wikipedia'' 12 times obtaining the same five documents (2,851 tokens) each time.

% ===== Disclosures =====

\section{Disclosures}
\label{app:disclosures}

\paragraph{AI assistance.}
We used generative AI to polish the manuscript and assist with coding. The authors reviewed all outputs and take full responsibility for the final text and implementation.

\paragraph{Benchmark use and licensing.}
We use SWE-bench Pro and BrowseComp-Plus for evaluation and analysis. For SWE-bench Pro, tasks are accessed through Harbor, and the underlying source code remains governed by the licenses of the respective repositories. For BrowseComp-Plus, both the dataset and the retrieval corpus are listed under the MIT License.
% \section{Example Appendix}
% \label{sec:appendix}

\end{document}